\documentclass[letterpaper]{article} 
\usepackage[preprint]{aaai2027}  
\usepackage[hyphens]{url}  
\usepackage{graphicx} 
\usepackage{natbib}  
\usepackage{caption} 
\usepackage{algorithm}
\usepackage{algorithmic}

\usepackage{amsmath}
\usepackage{amssymb}
\usepackage{adjustbox}
\usepackage{colortbl}

\usepackage{newfloat}
\usepackage{listings}
\DeclareCaptionStyle{ruled}{labelfont=normalfont,labelsep=colon,strut=off} 
\floatstyle{ruled}
\newfloat{listing}{tb}{lst}{}
\floatname{listing}{Listing}

\usepackage{booktabs}

\usepackage{booktabs}
\usepackage{tabularx}
\usepackage{array}
\usepackage{multirow}
\usepackage{diagbox}
\usepackage{scalefnt}
\usepackage{xcolor}
\usepackage{tcolorbox}
\usepackage{enumitem}
\tcbuselibrary{breakable}

\newcolumntype{Y}{>{\centering\arraybackslash}X}
\newcolumntype{L}[1]{>{\raggedright\arraybackslash}p{#1}}
\newcolumntype{C}[1]{>{\centering\arraybackslash}p{#1}}
\definecolor{lightroyalblue}{HTML}{F6F8FD}
\definecolor{mycite}{gray}{0}
\definecolor{mygray}{gray}{.9}
\definecolor{Rou}{RGB}{251,241,235}
\newtcolorbox{abox}{colback=lightroyalblue,colframe=black,boxrule=0.5pt}

\makeatletter
\newcommand{\thickhline}{%
    \noalign {\ifnum 0=`}\fi \hrule height 1pt
    \futurelet \reserved@a \@xhline
}
\makeatother

\usepackage{xcolor} 
\usepackage{soul}   
\setul{0.5ex}{0.3ex}
\newcommand{\colorul}[2][orange]{%
  \bgroup
  \setulcolor{#1}%
  \ul{#2}%
  \egroup
}

\usepackage{pifont}
\definecolor{bg_prompt}{RGB}{235,245,255}
\definecolor{bg_ours}{RGB}{240,248,255}
\definecolor{c_correct}{RGB}{0,120,0}
\definecolor{c_wrong}{RGB}{180,0,0}
\newcommand{\cmark}{\textcolor{c_correct}{\ding{51}}}
\newcommand{\xmark}{\textcolor{c_wrong}{\ding{55}}}
\newcommand{\correct}[1]{\colorul[green]{#1}}
\newcommand{\wrong}[1]{\colorul[red]{#1}}

\title{Learning What to Look At: \\ Visual-Advantage On-Policy Distillation for MLLMs}
\author{
    Ningyuan Liu\textsuperscript{\rm 1},
    Jusheng Zhang\textsuperscript{\rm 1},
    Qinglin Zeng\textsuperscript{\rm 1},
    Jin Jiang\textsuperscript{\rm 2},
    Wenhao Wang\textsuperscript{\rm 3}\thanks{Corresponding authors.},
    Keze Wang\textsuperscript{\rm 1}\footnotemark[1]
}
\affiliations{
    \textsuperscript{\rm 1}School of Computer Science and Engineering, Sun Yat-sen University\\
    \textsuperscript{\rm 2}College of Computing and Artificial Intelligence, United Arab Emirates University\\
    \textsuperscript{\rm 3}Vast Intelligence Lab
    \\ wangwenhao@vastilab.com, kezewang@gmail.com
}

\begin{document}
\maketitle

\begin{abstract}
Multimodal Large Language Models (MLLMs) still face challenges with fine-grained visual understanding. Recent on-policy distillation (OPD) frameworks have emerged as an effective paradigm to improve model alignment by leveraging a stronger or privileged teacher view. However, a common issue in distilling MLLMs is that the teacher's target distribution naturally carries strong language priors inherited from the underlying language model. This can cause the distilled model to rely excessively on textual context rather than visual evidence, potentially reinforcing hallucinations. To alleviate this issue, we propose Visual-Advantage On-Policy Distillation (VA-OPD). Specifically, alongside the standard informative view, we introduce a vision-corrupted negative view to isolate the language prior. By measuring the token-level logit gap between these two views, we adjust the teacher's target distribution to amplify tokens that heavily depend on visual content, while employing a plausibility gate to maintain grammatical well-formedness. This approach allows the student model to learn explicit visual grounding during training without introducing any inference-time overhead. Experiments demonstrate that VA-OPD consistently improves fine-grained visual understanding across multiple benchmarks and effectively mitigates language-prior bias, offering an efficient and robust distillation paradigm for MLLMs.
\end{abstract}

\section{Introduction}

Recent advancements in Multimodal Large Language Models (MLLMs), such as aligning powerful visual encoders \citep{radford2021clip} with pretrained language models, have led to strong performance across a wide range of vision-language tasks \citep{alayrac2022flamingo,li2023blip2,dai2023instructblip,zhu2023minigpt4,driess2023palm,zheng2024gpt4v,bai2023qwenvl,brohan2023rt2,masry2022chartqa,yue2024mmmu,llava,qwenvl}. Despite this remarkable progress, MLLMs remain unreliable when evaluated on fine-grained visual understanding. Tasks that require resolving localized spatial relations, reading small text, or grounding answers in specific visual details continue to expose a significant gap between model capabilities and human perception \citep{vstar,mmvp}. This deficiency is deeply rooted in the architecture of current MLLMs, where high-resolution visual signals are often heavily compressed or pooled \citep{liu2024improved,laurencon2024idefics2,chen2023internvl}, causing subtle visual cues to be easily overshadowed by the robust autoregressive text generation process. A persistent symptom of this deficiency is that models often generate answers based on what is linguistically probable rather than what is visually present, leading to severe object hallucination and language-prior bias \citep{pope,rohrbach2018object}. For example, when queried about common objects in ambiguous visual contexts, the model might output statistically frequent attributes (e.g., describing a sky as blue) even if the localized image regions present contradictory evidence.

\begin{figure*}[t]
\centering
\includegraphics[width=\textwidth]{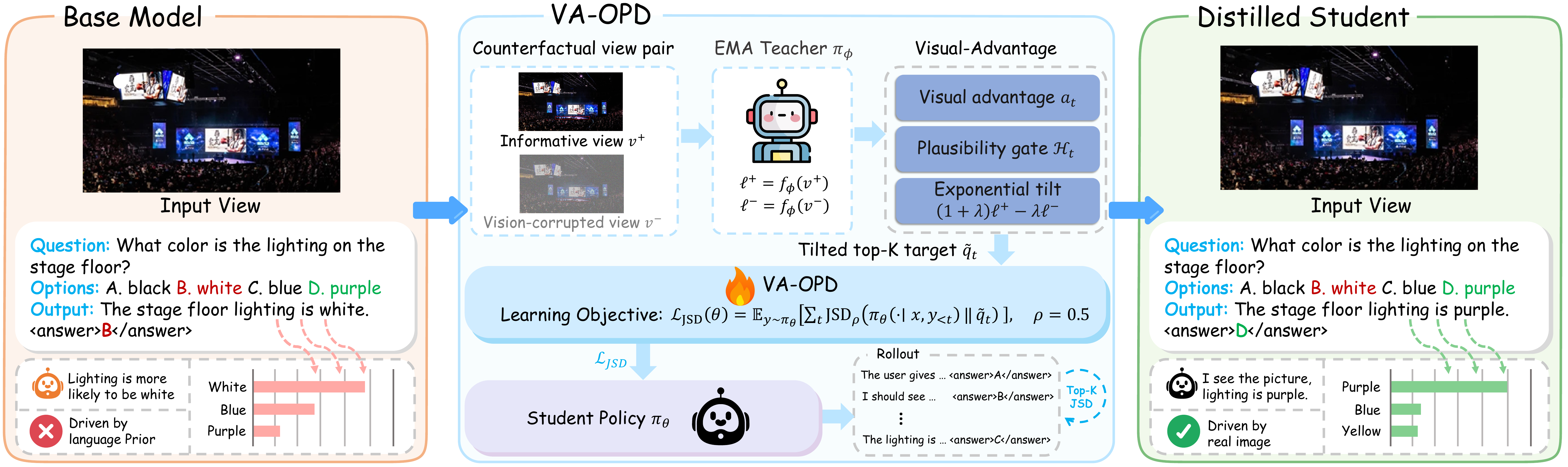}
\caption{\textbf{Overview of VA-OPD.} The student policy $\pi_{\theta}$ samples on-policy rollouts, while an EMA teacher $\pi_{\phi}$ forwards a counterfactual view pair, the informative view $v^{+}$ and the vision-corrupted view $v^{-}$, to produce two logit sets $\ell^{+}$ and $\ell^{-}$. From these we form the visual advantage $a_{t}$, apply a plausibility gate $\mathcal{H}_{t}$, and tilt the informative distribution to obtain the top-$K$ target $\tilde{q}_{t}$. The student is then aligned to $\tilde{q}_{t}$ through the on-policy Jensen-Shannon objective $\mathcal{L}_{\mathrm{JSD}}$, which steers a prior-driven answer toward the visually grounded one at no inference-time cost.}
\label{fig:mainflow}
\end{figure*}

To improve model alignment on such tasks, post-training methods have become standard practice. Among them, On-Policy Distillation (OPD) has emerged as a particularly effective paradigm \citep{agarwal2024onpolicy,gu2024minillm}. Figure~\ref{fig:mainflow} gives an overview of our framework. Rather than relying on a fixed offline corpus, OPD supplies dense, token-level supervision directly on sequences actively sampled from the current student. Because the supervision is evaluated on the student's own distribution, OPD stays close to the deployment regime and avoids the exposure bias of purely offline imitation, which makes it well suited to transferring fine-grained perceptual behavior into the model. This dynamic feedback loop ensures that the student learns to correct its own specific failure modes and distribution shifts during generation.

Building on this foundation, recent frameworks have extended the OPD paradigm to multimodal perception by pairing each training example with a stronger or privileged teacher view \citep{visionopd}. For instance, the teacher may be provided with an evidence-centered region crop, while the student is distilled to recover the same evidence from the full image. This information asymmetry allows the teacher to bypass the standard visual search bottleneck, effectively serving as an oracle that provides an idealized perceptual target for the student. While this effectively teaches the student where to look, we identify a critical limitation within the standard OPD target itself. Because the teacher shares the same underlying language backbone as the student, its next-token distribution naturally inherits strong language priors. At many sequence positions, the teacher assigns high probabilities to tokens that form fluent text continuations, largely independent of the visual input. Distilling this raw distribution transfers linguistic regularity but fails to isolate which tokens actually depend on the visual evidence, potentially reinforcing the exact prior-driven shortcuts that cause hallucinations \citep{pope}. In short, this language-prior trap means that the standard OPD target specifies what to say, but not necessarily what to rely on.

To address this issue, we propose Visual-Advantage On-Policy Distillation (VA-OPD), a framework that makes visual dependence an explicit component of the distillation signal. Instead of treating the raw privileged-view distribution as the target, we augment the standard informative view with a vision-corrupted negative view, whose predictions reflect the underlying language prior alone. By constructing a negative view that deliberately obfuscates localized semantic visual information while rigidly maintaining the input modality format and text prompt, we can safely decouple the textual prior from genuine visual comprehension. By measuring the token-level logit gap between these two views, we define a visual advantage that quantifies how much each candidate token relies on the actual image. Intuitively, a token that the teacher supports only because of the image receives a large advantage, whereas a fluent but prior-driven continuation receives an advantage close to zero. We then adjust the teacher's target distribution to amplify high-advantage tokens, steering the student toward decisions grounded in visual evidence rather than text statistics. To maintain grammatical well-formedness and ensure that the adjustment does not forcefully distort the structural integrity of the base language model's pre-trained distribution, we employ a plausibility gate that confines this adjustment to candidates the teacher already considers reasonable. Because this mechanism acts solely on the training objective, the student operates via a standard single forward pass during inference, introducing no additional computational cost. Empirically, this design not only sharpens fine-grained perception but also recovers the holistic-understanding regressions that reinforcement-learning and purely privileged-view training tend to induce, which we analyze in detail in our experiments.

Our contributions are summarized as follows. 
\textbf{i)} We identify that the teacher target in standard multimodal on-policy distillation carries a strong language-prior bias, which limits the visual grounding of the distilled student model. 
\textbf{ii)} We propose VA-OPD, an efficient framework that leverages the token-level logit gap between an informative and a vision-corrupted teacher view to adjust the distillation target toward visually grounded tokens. 
\textbf{iii)} We demonstrate through extensive experiments on 4B and 9B models that VA-OPD improves fine-grained visual understanding and mitigates language-prior bias across multiple benchmarks, overcoming the holistic regressions associated with RL and privileged-view targets without adding inference-time overhead.

\section{Related Works}

\noindent\textbf{On-Policy Distillation.}
Knowledge distillation matches a student to a teacher's output distribution \citep{hinton2015distilling}. Offline variants train the student on static teacher-labeled sequences, which leaves a mismatch between training and generation; on-policy distillation removes it by computing the teacher signal on sequences sampled from the current student, so that supervision is evaluated on states the student actually visits \citep{agarwal2024onpolicy}. Vision-OPD \citep{visionopd} extends this to perception by pairing each example with a privileged teacher view, typically an evidence-centered region crop, and distilling from that view through a top-$K$ logit objective with an exponential-moving-average teacher. We retain this scaffold and differ in how the target is formed: instead of distilling the privileged-view distribution directly, we recompose its probability mass to reflect visual dependence.

\noindent\textbf{Reinforcement Learning for Multimodal LLMs.}
Reinforcement learning from verifiable or outcome rewards is a standard post-training tool for language and multimodal models \citep{guo2025deepseekr1}. GRPO \citep{grpo} estimates a relative advantage from a group of sampled responses, which removes the need for a separate value network, and DAPO \citep{dapo} refines its clipping and dynamic-sampling rules. Applied to perception, such methods sharpen the behaviors that the reward can measure, but a sequence-level scalar reward gives no token-level guidance about where visual evidence should enter the answer; reward-optimized models consequently tend to improve on the optimized metric while regressing on holistic understanding, as the GRPO and DAPO baselines do in our experiments. On-policy distillation supplies dense token-level supervision on the student's own rollouts, which we further shape to reflect visual dependence rather than outcome correctness alone.

\noindent\textbf{Mitigating Language-Prior Bias in Multimodal LLMs.}
MLLMs frequently answer from language statistics rather than from the image, which manifests as object hallucination and weak fine-grained perception \citep{pope,mmvp} and is commonly attributed to a language backbone whose prior dominates the comparatively weaker visual evidence. Existing mitigations are either inference-time, recalibrating the decoding distribution to suppress prior-driven answers \citep{leng2024vcd} at additional decoding cost and with the model left unchanged, or data-centric, adding grounding supervision or optimizing against curated hallucinated responses \citep{gunjal2024detecting} at additional annotation cost. We instead treat language-prior bias as a property of the distillation target: estimating how much each token depends on the image and steering the target toward visually dependent tokens reduces reliance on the prior while leaving inference unchanged, and is therefore complementary to the on-policy frameworks above.

\section{Method}

\subsection{Preliminaries and Problem Formulation}
We formulate the multimodal generation process as a discrete-time Markov Decision Process (MDP). Let the state at step $t$ be defined by the context and the generated history $s_t = (q, v, y_{<t})$, where $q$ is the textual query, $v$ is the visual input, and $y_{<t}$ denotes the sequence of tokens generated thus far. The student policy $\pi_{\theta}(a_t \mid s_t)$ maps the state to a probability distribution over the action space, which corresponds to the vocabulary $\mathcal{V}$.

Our framework builds upon the on-policy self-distillation paradigm established by Vision-OPD \citep{visionopd}. To construct the supervisory signal, we maintain a teacher model $\pi_{\phi}$ parameterized via an exponential moving average (EMA) of the student's weights:
\begin{equation}
\phi\leftarrow(1-\tau)\,\phi+\tau\,\theta,\quad \tau=0.05.
\end{equation}
This momentum-based formulation is theoretically crucial for ensuring the stability of the policy gradient updates. By smoothly tracking the student, the teacher provides targets strictly on the manifold of sequences actually visited by $\pi_{\theta}$, effectively minimizing the distribution shift objective $\mathbb{E}_{y \sim \pi_\theta} [ D_{\mathrm{KL}}(\pi_{\theta} \parallel \pi_{\phi}) ]$ that bounds standard offline imitation errors.

At any generation step $t$, the teacher operates on an informative view $v^{+}$ of the image. In the privileged setting, this view is instantiated as an evidence-centered region crop, allowing the teacher to bypass global resolution bottlenecks. The pre-softmax logits produced by the teacher, conditioned on a visual input $u$, are formalized as:
\begin{equation}
\ell_{t}(u)=f_{\phi}(q,u,y_{<t})\in\mathbb{R}^{|\mathcal{V}|}.
\end{equation}
The standard informative distribution is defined as $p_{t}^{+}=\mathrm{softmax}(\ell_{t}(v^{+}))$. While standard OPD distills the student directly toward $p_{t}^{+}$, this uncalibrated target inherently absorbs the dense language prior embedded within the base language model. 

\subsection{Visual-Advantage Distillation and Theoretical Analysis}
\begin{figure*}[t]
\centering
\includegraphics[width=\textwidth]{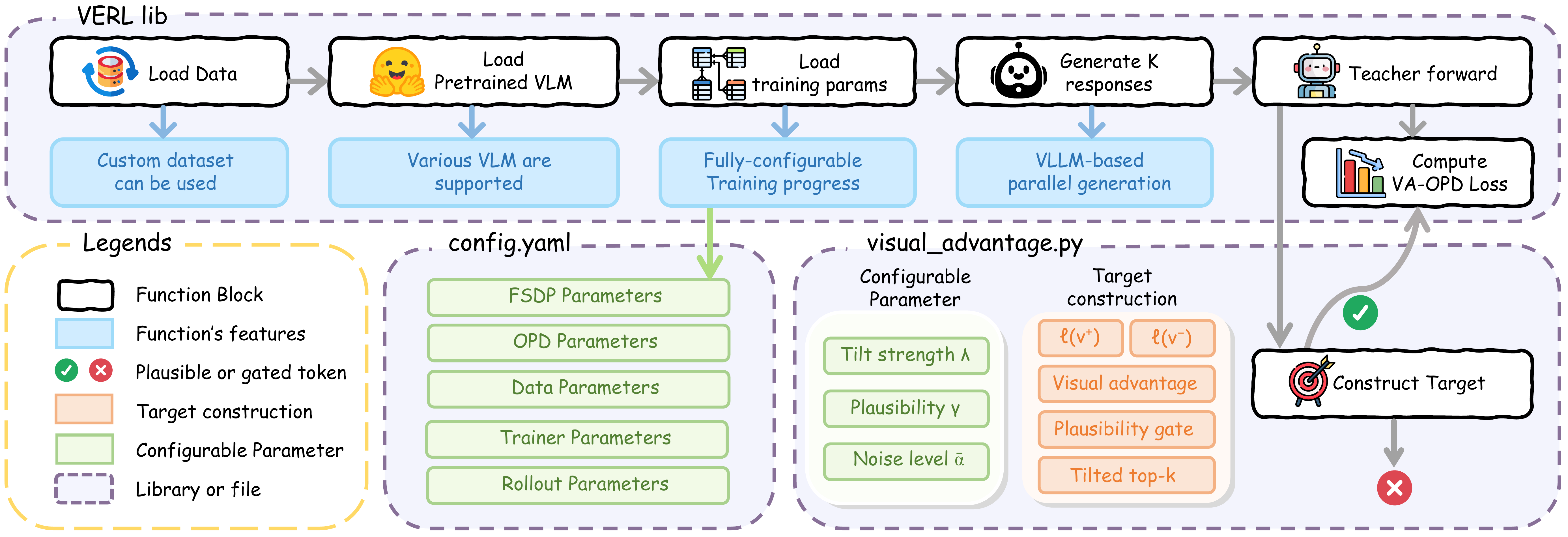}
\caption{\textbf{Implementation of VA-OPD on the verl framework.} The main loop loads data, model, and configuration, generates $K$ rollouts with a vLLM backend \citep{kwon2023vllm}, and runs the teacher forward to obtain the two-view logits. The \texttt{visual\_advantage.py} module then constructs the distillation target by computing the visual advantage from $\ell(v^{+})$ and $\ell(v^{-})$, gating implausible candidates, and renormalizing the tilted logits over the top-$K$ support, before the VA-OPD loss is evaluated.}
\label{fig:verlflow}
\end{figure*}

Multimodal Large Language Models typically rely on the structural statistics of their pre-training corpora. Consequently, the conditional probability $p_{t}^{+}$ often heavily weights linguistically probable continuations regardless of the localized visual evidence. To rigorously isolate the visual dependency, we formulate a counterfactual probing mechanism utilizing a vision-corrupted view $v^{-}$. We synthesize $v^{-}$ by forward-diffusion corruption of the preprocessed visual input, $v^{-}=\sqrt{\bar{\alpha}}\,v+\sqrt{1-\bar{\alpha}}\,\varepsilon$ with $\varepsilon\sim\mathcal{N}(0,I)$, which obfuscates semantic evidence while preserving the textual context and the token layout. All reported runs use $\bar{\alpha}=0$, so $v^{-}$ carries no image information at all and $p_t^{-}$ realizes the pure language prior. 

The resulting baseline distribution $p_{t}^{-}=\mathrm{softmax}(\ell_{t}(v^{-}))$ theoretically approximates the marginal language prior $P_{\mathrm{LM}}(w \mid q, y_{<t})$. We formalize the token-level visual advantage $a_t$ as the logit differential:
\begin{equation}
a_{t}(w)=\ell_{t}(v^{+})(w)-\ell_{t}(v^{-})(w).
\end{equation}
From an information-theoretic perspective, assuming the logits approximate unnormalized log-probabilities, $a_t(w)$ serves as an estimator for the Pointwise Mutual Information (PMI) between the token $w$ and the visual evidence $v^{+}$ conditioned on the context:
\begin{equation}
a_t(w) \approx \log \frac{P(w \mid v^+, q, y_{<t})}{P(w \mid v^-, q, y_{<t})} \approx \mathrm{PMI}(w; v^+ \mid q, y_{<t}).
\end{equation}
To enforce visual alignment, we apply an exponential tilting mechanism parameterized by a strength scalar $\lambda\ge 0$:
\begin{equation}
\tilde{\ell}_{t}=\ell_{t}(v^{+})+\lambda\, a_{t}.
\end{equation}
This induces the tilted target distribution:
\begin{equation}
\label{eq:tilt}
\tilde{q}_{t}(w) = \frac{p_{t}^{+}(w)\,\exp\!\big(\lambda\, a_{t}(w)\big)}{Z_t(\lambda)},
\end{equation}
where $Z_t(\lambda) = \sum_{w' \in \mathcal{V}} p_{t}^{+}(w')\exp(\lambda a_{t}(w'))$ is the partition function.

\textbf{Proposition 1 (Prior Cancellation).} \textit{The exponential tilting in Equation~\ref{eq:tilt} strictly monotonically decreases the influence of the pure language prior parameterized by $p_{t}^{-}$.}

\textit{Proof.} Taking the logarithm of $\tilde{q}_{t}(w)$ and expanding the advantage term, we observe:
\begin{align}
\log \tilde{q}_{t}(w) &= \log p_{t}^{+}(w) - \log Z_t(\lambda) \nonumber \\
&\quad + \lambda \big(\ell_{t}(v^{+})(w) - \ell_{t}(v^{-})(w)\big) \nonumber \\
&= (1+\lambda)\log p_{t}^{+}(w) - \lambda \log p_{t}^{-}(w) - C_t,
\end{align}
where $C_t$ absorbs the partition functions. The negative coefficient $-\lambda$ applied to the log-probability of the corrupted view proves that the target distribution actively discounts tokens supported solely by the textual prior. $\blacksquare$

Appendix~\ref{app:theory} restates this in quantitative form: the expected visual advantage of the target, $A(\lambda)=\mathbb{E}_{\tilde{q}_t}[a_t]$, satisfies $dA/d\lambda=\operatorname{Var}_{\tilde{q}_t}(a_t)\ge 0$, so a step is reshaped in proportion to the variance of $a_t$ across its candidates and is unchanged where that variance vanishes.

Applying this tilt globally over $\mathcal{V}$ introduces optimization instability, as low-probability tokens in the denominator $p_{t}^{-}(w)$ can cause the advantage to explode. We restrict the feasible set of actions by defining a plausibility gate based on the informative distribution's maximum response:
\begin{equation}
\mathcal{H}_{t}=\big\{\,w\in \mathcal{V}:\,p_{t}^{+}(w)\ge\gamma\max_{w'}p_{t}^{+}(w')\,\big\},
\end{equation}
with $\gamma \in (0, 1]$. The gated logit is then defined as:
\begin{equation}
\hat{\ell}_{t}(w)=
\begin{cases}
\ell_{t}(v^{+})(w) + \lambda\, a_t(w), & w\in\mathcal{H}_{t},\\[2pt]
-F, & \text{otherwise},
\end{cases}
\end{equation}
where $F$ is a finite suppression constant, set to $10^{4}$. The gate therefore determines the set on which the target places mass, and not only the set on which the tilt acts. The floor is kept finite rather than $-\infty$ so that $\tilde{q}_{t}$ remains absolutely continuous with respect to $p_{t}^{+}$; otherwise the mixture used by the objective below is undefined.

\textbf{Theorem 1 (Gate-Controlled Divergence).} \textit{Write $\operatorname{osc}_{\mathcal{H}_t}(a_t)$ for the range of $a_t$ over the gate. The tilted target satisfies}
\begin{equation}
D_{\mathrm{KL}}\!\left(\tilde{q}_{t}\,\|\,p_{t}^{+}\right)\le\lambda\operatorname{osc}_{\mathcal{H}_t}(a_t)+\log K,
\end{equation}
\textit{and whenever the corrupted view obeys $p_{t}^{-}(w)\ge\delta$ on the gate $\mathcal{H}_t$,}
\begin{equation}
D_{\mathrm{KL}}\!\left(\tilde{q}_{t}\,\|\,p_{t}^{+}\right)\le\lambda\log\tfrac{1}{\gamma\delta}+\log K .
\end{equation}

\textit{Proof sketch.} On the gate $\log(\tilde{q}_{t}/p_{t}^{+})=\lambda a_t-\log Z_t$, so the divergence equals $\lambda\mathbb{E}_{\tilde{q}_t}[a_t]-\log Z_t$. Bounding $Z_t$ below by $P_{\mathcal{H}}e^{\lambda\min a_t}$, where $P_{\mathcal{H}}$ is the mass of the gate under $p_{t}^{+}$, yields the first inequality, since the arg-max of $p_{t}^{+}$ always passes the gate and hence $P_{\mathcal{H}}\ge 1/K$. The gate then confines $\log p_{t}^{+}$ to a band of width $\log(1/\gamma)$, which together with $p_{t}^{-}\ge\delta$ bounds the oscillation of $a_t$. We state the divergence in this direction because the gate renders $\tilde{q}_t$ absolutely continuous with respect to $p_{t}^{+}$ but not conversely. Appendix~\ref{app:theory} gives the full argument, and shows that the companion bound $\mathrm{JSD}_{\rho}\le\log 2$ makes the objective itself insensitive to $F$. $\blacksquare$

\subsection{Optimization Objective and Cost}

The gated logits $\hat{\ell}_{t}$ are renormalized over the top-$K$ support to yield the final dense target $\tilde{q}_{t}$. The parameter updates are governed by the generalized Jensen-Shannon divergence (JSD):
\begin{equation}
\mathcal{L}_{\mathrm{JSD}}(\theta)=\mathbb{E}_{y\sim\pi_{\theta}}\!\left[\sum_{t=1}^{|y|} \mathrm{JSD}_{\rho}\!\big(\pi_{\theta}(\cdot\mid s_t)\,\big\|\,\tilde{q}_{t}\big)\right],
\end{equation}
where $\rho \in (0, 1)$ acts as the interpolation weight controlling the mixture distribution $M_t = \rho \pi_\theta + (1-\rho)\tilde{q}_t$. We set $\rho = 0.5$. Unlike the asymmetric KL divergence, JSD yields a bounded gradient update. The gradient estimator with respect to the student's parameters can be derived as:
\begin{equation}
\begin{aligned}
\nabla_{\theta} \mathcal{L}_{\mathrm{JSD}}
=& \mathbb{E}_{y \sim \pi_{\theta}} \Bigg[
\sum_{t} \frac{1}{2} \nabla_{\theta}
D_{\mathrm{KL}}\!\left(\pi_{\theta} \parallel M_t\right) \\
&
+ \log\!\left(
\frac{\pi_{\theta}(\cdot \mid s_t)}{M_t}
\right)
\nabla_{\theta} \log \pi_{\theta}(y_t \mid s_t)
\Bigg].
\end{aligned}
\end{equation}

This formulation seamlessly integrates with the standard on-policy reward term. Algorithm~\ref{alg:vaopd} delineates the complete optimization process.

\begin{algorithm}[t]
\caption{One VA-OPD optimization step}
\label{alg:vaopd}
\begin{algorithmic}[1]
\STATE \textbf{Input:} MDP state $x=(q,v)$; student $\pi_\theta$; EMA teacher $\pi_\phi$; strength $\lambda$; threshold $\gamma$; top-$K$
\STATE Rollout trajectories $\{y^{(i)}\}\sim\pi_\theta(\cdot\mid x)$
\STATE Construct informative view $v^{+}$ and corrupted view $v^{-}$
\FOR{each sequence position $t$}
\STATE Forward teacher to compute $\ell_t(v^{+})$ and $\ell_t(v^{-})$
\STATE Calculate PMI estimator $a_t \leftarrow \ell_t(v^{+})-\ell_t(v^{-})$
\STATE Construct plausibility gate $\mathcal{H}_t$ based on $\gamma$
\STATE Apply restricted tilt to obtain $\hat{\ell}_t$ and normalize to $\tilde{q}_t$
\ENDFOR
\STATE Compute gradient $\nabla_{\theta} \mathcal{L}_{\mathrm{JSD}}$
\STATE Update $\theta \leftarrow \theta - \eta \nabla_{\theta} \mathcal{L}_{\mathrm{JSD}}$
\STATE Update teacher parameters $\phi \leftarrow (1-\tau)\phi + \tau\theta$
\end{algorithmic}
\end{algorithm}

The computational overhead is localized exclusively to a single supplemental forward pass of the teacher over $v^{-}$, executing offline relative to the generation phase. During inference, the visual-advantage mechanism is completely detached, allowing $\pi_\theta$ to execute standard autoregressive decoding with strict zero latency overhead.

\section{Experiments}

\subsection{Experimental Settings}
\label{sec:setup}
\textbf{Models and framework.}
We build VA-OPD on the on-policy distillation framework of Vision-OPD \citep{visionopd} and apply it to the Qwen-VL family \citep{qwenvl} at two scales, a 4B and a 9B model. Training uses a group size of $n{=}8$ rollouts, a top-$K$ target with $K{=}100$, an EMA teacher rate of $\tau{=}0.05$, and a generalized Jensen-Shannon divergence with $\rho{=}0.5$. The visual-advantage strength is $\lambda{=}1$ and the plausibility gate is $\gamma{=}0.1$. The informative view is the privileged region crop used by Vision-OPD, and the negative view is the vision-corrupted counterpart. All models are trained for one epoch on the Vision-OPD-6K training set of \citet{visionopd} under identical optimization settings, so that differences reflect the objective rather than the budget. Figure~\ref{fig:verlflow} summarizes how VA-OPD is realized on top of the verl training stack \citep{sheng2025hybridflow}, where the teacher forward supplies the two-view logits that a dedicated target-construction module turns into the tilted top-$K$ target consumed by the loss.

\noindent\textbf{Benchmarks.}
We evaluate on eight benchmarks that span fine-grained and holistic understanding. The fine-grained group contains V$^\ast$ \citep{vstar}, HR-Bench at 4K and 8K resolution \citep{hrbench}, and ZoomBench \citep{zoombench}. The holistic and hallucination group contains MMStar \citep{mmstar}, CV-Bench \citep{cvbench}, MMVP \citep{mmvp}, and POPE \citep{pope}. We report per-benchmark accuracy and the unweighted average.

\noindent\textbf{Baselines.}
Following the protocol of Vision-OPD \citep{visionopd}, we compare against the untuned base model and against representative training methods trained on the same training set, namely SFT on the self-teacher, GRPO \citep{grpo}, DAPO \citep{dapo}, OPSD \citep{zhao2026opsd}, and the privileged-view Vision-OPD teacher.

\noindent\textbf{Evaluation.}
All methods are decoded greedily under vLLM (temperature $0$, seed $42$, at most $32{,}768$ generated tokens) and scored by the same judge model, so that the reported differences are attributable to the training method rather than to evaluation variance.

\subsection{Main Results}
\begin{table*}[!t]
\centering
\caption{\textbf{Main results at the 4B and 9B scales} across eight fine-grained and holistic benchmarks. Best per column within each scale in \textbf{bold}.}
\label{tab:main}
\vspace{1mm}
\small
\renewcommand{\arraystretch}{1.12}
\setlength{\tabcolsep}{3.6pt}
\begin{tabularx}{\linewidth}{@{}l*{9}{>{\centering\arraybackslash}X}@{}}
\toprule
\textbf{Method} & \textbf{V$^\ast$} & \textbf{HR-4K} & \textbf{HR-8K} & \textbf{Zoom} & \textbf{MMStar} & \textbf{CV-Bench} & \textbf{MMVP} & \textbf{POPE} & \textbf{Avg.} \\
\midrule
\rowcolor{gray!8}
\multicolumn{10}{@{}l@{}}{\textit{4B models}} \\
Qwen3.5-4B & 84.29 & 84.38 & 80.13 & 47.69 & 78.53 & 87.13 & 76.67 & 88.28 & 78.39 \\
GRPO & 83.77 & 82.63 & 78.25 & 55.38 & 70.60 & 87.24 & \textbf{79.33} & 86.37 & 77.95 \\
DAPO & 84.82 & 84.00 & 78.00 & 55.74 & 72.27 & 86.95 & \textbf{79.33} & 86.62 & 78.47 \\
SFT & 78.01 & 79.75 & 76.38 & 54.67 & 68.40 & 85.70 & 78.33 & 87.48 & 76.09 \\
OPSD & 85.34 & 82.25 & 79.38 & 53.85 & 75.07 & 87.27 & 78.68 & 88.83 & 78.83 \\
Vision-OPD & 89.53 & 83.00 & 80.62 & 58.82 & 77.93 & 87.00 & 77.67 & \textbf{88.93} & 80.44 \\
\rowcolor{gray!10}
\textbf{VA-OPD} & \textbf{90.05} & \textbf{86.62} & \textbf{82.38} & \textbf{59.64} & \textbf{79.07} & \textbf{88.88} & 77.00 & 88.89 & \textbf{81.57} \\
\midrule
\rowcolor{gray!8}
\multicolumn{10}{@{}l@{}}{\textit{9B models}} \\
Qwen3.5-9B & 82.72 & 85.75 & 80.63 & 52.07 & \textbf{83.07} & 88.29 & 83.33 & 88.88 & 80.59 \\
GRPO & 85.34 & 86.88 & 83.25 & 57.51 & 73.40 & 87.78 & 81.67 & 87.78 & 80.45 \\
DAPO & 88.48 & 86.25 & 84.13 & 55.62 & 75.67 & 87.30 & 79.33 & 87.54 & 80.54 \\
SFT & 82.20 & 83.50 & 80.25 & 58.46 & 73.33 & 87.97 & 80.67 & 87.47 & 79.23 \\
OPSD & 89.53 & 84.00 & 81.25 & 57.51 & 79.13 & 87.45 & 80.67 & 87.48 & 80.88 \\
Vision-OPD & 87.43 & 85.38 & 84.25 & \textbf{64.50} & 81.93 & 85.51 & 81.33 & \textbf{89.82} & 82.52 \\
\rowcolor{gray!10}
\textbf{VA-OPD} & \textbf{91.62} & \textbf{87.62} & \textbf{84.62} & 62.84 & 82.33 & \textbf{88.56} & \textbf{84.67} & 89.53 & \textbf{83.97} \\
\bottomrule
\end{tabularx}
\end{table*}
Table~\ref{tab:main} reports the comparison at both scales. At 4B, VA-OPD attains the best average accuracy at $81.57$ and leads on six of the eight benchmarks, including the hardest fine-grained benchmark V$^\ast$ at $90.05$, both HR-Bench resolutions, ZoomBench, CV-Bench, and MMStar. The reinforcement-learning and off-policy baselines improve some fine-grained scores over the base model but degrade sharply on holistic understanding: MMStar falls to $68.40$ for SFT, $70.60$ for GRPO, and $72.27$ for DAPO, well below the base model at $78.53$. The privileged-view Vision-OPD teacher avoids this collapse and reaches a $80.44$ average, and VA-OPD improves further to $81.57$ while keeping the strongest fine-grained accuracy.

The same trend holds at 9B, where VA-OPD reaches an average of $83.97$ and leads on five of the eight benchmarks, including V$^\ast$ at $91.62$, both HR-Bench settings, CV-Bench, and MMVP at $84.67$. The holistic collapse of the reinforcement-learning and off-policy baselines persists, with MMStar between $73.33$ and $79.13$ for SFT, GRPO, DAPO, and OPSD. The privileged-view teacher reaches $82.52$ on average, and VA-OPD improves it by $1.45$ points to $83.97$. The consistency of the effect across the two scales indicates that the visual-advantage signal is not tied to a particular capacity regime, and reflects the pattern the target is designed to produce, since amplifying image-dependent tokens sharpens perception without discarding the general competence carried by the informative view.

\subsection{Additional Fine-Grained and Hallucination Benchmarks}
\begin{table*}[t!]
\centering
\caption{Additional fine-grained and hallucination benchmarks. Hallusion denotes HallusionBench and RWQA denotes RealWorldQA. Best per column in bold.}
\small
\setlength{\tabcolsep}{4pt}
\renewcommand{\arraystretch}{1}
\begin{tabularx}{\textwidth}{@{}c l *{7}{Y}@{}}
\toprule
\textbf{Scale} & \textbf{Method} & \textbf{BLINK} & \textbf{Hallusion} & \textbf{MathVista} & \textbf{OCRBench} & \textbf{Q-Bench2} & \textbf{RWQA} & \textbf{Avg.} \\
\midrule
\multirow{3}{*}{4B} & Base        & \textbf{49.66} & \textbf{72.66} & 66.70 & 85.90 & 49.30 & 74.51 & 66.46 \\
                    & Vision-OPD  & 46.55 & 65.93 & 68.20 & 85.90 & \textbf{53.40} & 74.38 & 65.73 \\
                    & VA-OPD      & 47.61 & 69.51 & \textbf{72.20} & \textbf{86.80} & 53.30 & \textbf{75.16} & \textbf{67.43} \\
\midrule
\multirow{3}{*}{9B} & Base        & \textbf{50.97} & 71.29 & 68.40 & 88.80 & 42.50 & 75.42 & 66.23 \\
                    & Vision-OPD  & 47.87 & 72.03 & 69.30 & 89.60 & \textbf{53.10} & \textbf{77.78} & 68.28 \\
                    & VA-OPD      & 50.87 & \textbf{73.61} & \textbf{70.70} & \textbf{89.70} & 48.40 & 77.52 & \textbf{68.47} \\
\bottomrule
\end{tabularx}
\label{tab:extras}
\end{table*}
To further test the effect of VA-OPD on hallucination and low-level perception, we evaluate on six additional benchmarks that are not part of the main suite, namely BLINK \citep{fu2024blink}, HallusionBench \citep{guan2024hallusionbench}, MathVista \citep{lu2024mathvista}, OCRBench \citep{liu2024ocrbench}, Q-Bench2 \citep{zhang2024qbenchplus}, and RealWorldQA. Table~\ref{tab:extras} reports the results. At the 4B scale the privileged-view teacher regresses below the base model on average, most visibly on HallusionBench, where it drops from $72.66$ to $65.93$, and on BLINK. VA-OPD recovers these scores, raising HallusionBench back to $69.51$, and attains the best average at both scales, $67.43$ at 4B and $68.47$ at 9B. HallusionBench and BLINK are the most direct probes of language-prior reliance, and the fact that the privileged-view teacher regresses on them while VA-OPD does not supports the claim that the visual-advantage target reduces prior-driven answering.

\subsection{Comparison with State-of-the-Art Models}
\begin{table}[t]
\centering
\caption{\textbf{Comparison with state-of-the-art MLLMs} on fine-grained perception benchmarks. Results for external models are cited under their original evaluation protocols. Best per column in \textbf{bold}. Despite their small scale, the VA-OPD models attain the best average and the best ZoomBench accuracy, surpassing much larger open and closed models.}
\label{tab:sota}
\vspace{1mm}
\footnotesize
\renewcommand{\arraystretch}{1.12}
\setlength{\tabcolsep}{3pt}
\begin{tabularx}{\linewidth}{@{}lc*{5}{>{\centering\arraybackslash}X}@{}}
\toprule
\textbf{Model} & \textbf{Size} & \textbf{V$^\ast$} & \textbf{Zoom} & \textbf{HR-4K} & \textbf{HR-8K} & \textbf{Avg.} \\
\midrule
\rowcolor{gray!8}
\multicolumn{7}{@{}l@{}}{\textit{Closed-source models}} \\
GPT-5.2 & -- & 79.06 & 50.89 & 81.12 & 78.38 & 72.36 \\
GPT-5.4 & -- & 76.96 & 52.66 & 84.00 & 77.88 & 72.88 \\
Gemini-3.1-Pro & -- & 87.96 & 61.18 & \textbf{89.63} & \textbf{86.88} & 81.41 \\
\midrule
\rowcolor{gray!8}
\multicolumn{7}{@{}l@{}}{\textit{Open-source models}} \\
Qwen3.5-4B & 4B & 84.29 & 47.69 & 84.38 & 80.13 & 74.12 \\
Qwen3.5-9B & 9B & 82.72 & 52.07 & 85.75 & 80.63 & 75.29 \\
MiMo-VL-RL & 7B & 83.25 & 45.68 & 73.50 & 69.38 & 67.95 \\
Qwen3-VL-Instruct & 8B & 84.82 & 42.96 & 79.63 & 75.25 & 70.67 \\
DeepEyes & 7B & 85.86 & 46.51 & 75.13 & 72.63 & 70.03 \\
SenseNova-MARS & 8B & \textbf{92.15} & 47.81 & 83.13 & 78.38 & 75.37 \\
ZwZ & 8B & 87.96 & 56.69 & 83.63 & 81.75 & 77.51 \\
GLM-4.6V & 106B & 86.91 & 50.06 & 82.13 & 78.88 & 74.50 \\
Kimi-K2.5 & 1T & 87.43 & 52.43 & 80.00 & 75.25 & 73.78 \\
Qwen3-VL-Instruct & 235B & 91.10 & 56.09 & 86.13 & 80.38 & 78.43 \\
Qwen3.5 & 397B & 87.96 & 57.16 & 89.38 & 85.50 & 80.00 \\
\midrule
\rowcolor{gray!8}
\multicolumn{7}{@{}l@{}}{\textit{Our models}} \\
\textbf{VA-OPD-4B} & 4B & 90.05 & 59.64 & 86.62 & 82.38 & 79.67 \\
\rowcolor{gray!10}
\textbf{VA-OPD-9B} & 9B & 91.62 & \textbf{62.84} & 87.62 & 84.62 & \textbf{81.67} \\
\bottomrule
\end{tabularx}
\end{table}
We further position VA-OPD against a range of open and closed frontier models on the fine-grained perception benchmarks, using the numbers reported for those models (Table~\ref{tab:sota}). Despite operating at 4B and 9B parameters, VA-OPD is highly competitive. VA-OPD-9B attains the best average of $81.67$ and the best V$^\ast$ accuracy of $91.62$ in the comparison, surpassing much larger open models such as Qwen3.5-397B and closed models such as Gemini-3.1-Pro and GPT-5.4. This suggests that targeted visual-advantage distillation is an efficient route to strong fine-grained perception that does not rely on scale.

\subsection{Analysis of Language-Prior Robustness}
The holistic and hallucination benchmarks provide a direct read on language-prior reliance. A model that answers from the prior tends to gain on narrow localized cues while losing on broad scene understanding and on hallucination probes. The training baselines show this signature clearly, with MMStar collapsing by up to ten points relative to the base model even as some of their fine-grained scores rise. The privileged-view teacher is more balanced but still trails on CV-Bench and MMStar at 9B. VA-OPD does not show this trade-off. It maintains POPE at a level comparable to the base model at both scales, $88.89$ at 4B and $89.53$ at 9B, and it improves the holistic benchmarks over the privileged-view teacher, reaching $88.88$ and $88.56$ on CV-Bench and $79.07$ and $82.33$ on MMStar. Because the visual-advantage target moves probability mass toward tokens that depend on the image, the student is discouraged from defaulting to prior-driven continuations, which is consistent with the maintained hallucination robustness alongside improved perception.

\subsection{Subtask Decomposition on CV-Bench}
\begin{figure}[t]
\centering
\includegraphics[width=\columnwidth]{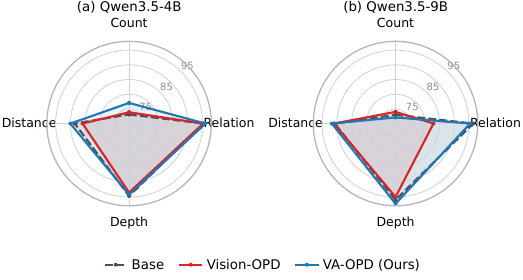}
\caption{CV-Bench subtask breakdown at both model scales, with the radial axis restricted to the high-accuracy range. The privileged-view teacher (Vision-OPD) regresses on Depth and Distance at 4B and loses $13.6$ points on spatial Relation at 9B, moving by at most about one point on the remaining subtasks. VA-OPD tracks the base model at both scales, staying within about one point of it on every subtask.}
\label{fig:cvbench_radar}
\end{figure}

To understand the source of VA-OPD's gains, we decompose CV-Bench into its four spatial subtasks (Figure~\ref{fig:cvbench_radar}). At 9B the privileged-view teacher, optimized to read isolated region crops, drops on the Relation subtask from $96.5$ to $82.9$, a loss of $13.6$ points, even though it stays within about one point of the base model on Count, Depth, and Distance. This localized drop accounts for almost all of its regression on CV-Bench overall. VA-OPD does not show it: Relation stands at $95.4$, and every subtask is within about one point of the base model. At 4B the same teacher regresses instead on Depth and Distance, so the subtask it gives up varies with scale, but in both cases the loss is confined to part of the spatial suite while VA-OPD tracks the base model throughout. This is consistent with pure crop-based distillation narrowing the model's relational and holistic perception, whereas the visual-advantage target, which amplifies image-dependent tokens across the entire distribution, preserves it.

\subsection{Efficiency Analysis}
\begin{figure}[t]
\centering
\includegraphics[width=\columnwidth]{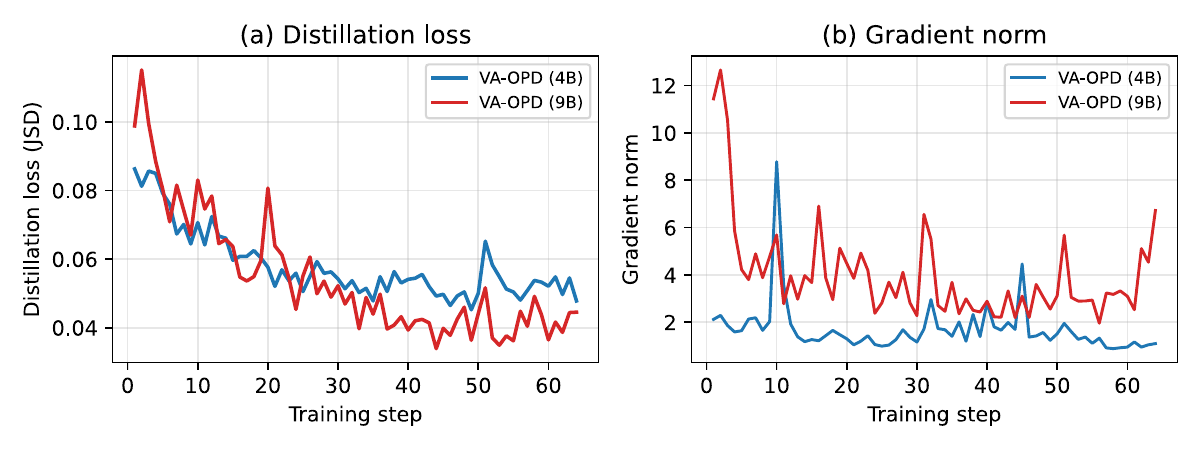}
\caption{Training dynamics of VA-OPD. (a) The distillation loss decreases smoothly and converges at both the 4B and 9B scales. (b) The gradient norm stays bounded throughout training. Together they indicate that the reshaped visual-advantage target provides a stable optimization signal.}
\label{fig:training}
\end{figure}

VA-OPD adds one teacher evaluation on the corrupted view per training step. This overhead is bounded and does not scale with the number of rollouts, since it is a property of the target construction rather than of sampling. At inference the distilled student is a single standard forward pass, identical in cost to the base model and to the privileged-view teacher. Methods that improve fine-grained perception through iterative cropping or additional visual passes at test time do not share this property. VA-OPD therefore delivers its gains without any deployment-time penalty. Figure~\ref{fig:training} plots the distillation loss over training, which converges stably at both scales.

\subsection{Effect of the Visual-Advantage Target}
Setting the strength to $\lambda{=}0$ reduces VA-OPD exactly to the privileged-view objective, so the difference between the Vision-OPD row and the VA-OPD row in Table~\ref{tab:main} isolates the contribution of the visual-advantage target. Turning the target on improves the average by $1.13$ points at 4B and $1.45$ points at 9B, and the improvement is concentrated exactly where the privileged-view teacher is weakest, on holistic and high-resolution understanding. This confirms that the gains come from reshaping the target toward visually grounded tokens and not from additional data or optimization budget.

\section{Conclusion}
We presented Visual-Advantage On-Policy Distillation, a method that makes visual dependence an explicit part of the distillation target for MLLMs. By contrasting an informative teacher view with a vision-corrupted view, VA-OPD estimates how much each token relies on the image and reshapes the teacher target to amplify visually grounded decisions, with a plausibility gate that preserves well-formedness. The method integrates into a standard on-policy distillation loop, adds only a bounded training-time cost, and leaves inference unchanged. Across eight benchmarks and two model scales it improves fine-grained visual understanding over strong reinforcement-learning and distillation baselines, and it removes the holistic-understanding regression that a purely privileged target induces. Because the signal comes entirely from the teacher's own predictions under two views, it needs no extra annotation or reward model. The training curves at both scales show that the reshaped target keeps optimization stable, with a converging loss and bounded gradients. We view the visual-advantage signal as a general tool for aligning multimodal distillation targets with visual evidence, and we expect it to extend to broader teacher constructions and to annotation-free training views.

\appendix

\twocolumn[
  \begin{center}
    {\Large\bf Supplementary Material\par}
    \vspace{3pt}
    {\large Learning What to Look At: Visual-Advantage On-Policy
     Distillation for MLLMs\par}
    \vspace{6pt}
    \rule{\textwidth}{0.5pt}
  \end{center}
  \vspace{10pt}
]

\section{Notation and the Exact Implemented Target}
\label{app:exact}

Throughout the appendix we fix a generation step $t$ and suppress it where it
creates no ambiguity. Let $s_t=(q,v,y_{<t})$ be the state, $\mathcal{V}$ the
vocabulary, and
\begin{equation}
p^{\pm}(w)=P_{\phi}\!\left(w \mid v^{\pm}, q, y_{<t}\right)
\end{equation}
the teacher's full-vocabulary conditional distributions under the informative
and the vision-corrupted view. Both are obtained by a softmax over the
teacher's pre-softmax logits $\ell(v^{\pm})$, so that
$\ell(u)(w)=\log P_{\phi}(w\mid u,q,y_{<t})+\log Z_u$ for a $w$-independent
constant $\log Z_u$.

\paragraph{Top-$K$ support.} Distillation is carried out on a restricted
support $\mathcal{S}_t\subset\mathcal{V}$ with $|\mathcal{S}_t|=K$. An
implementation detail that matters for the analysis is that $\mathcal{S}_t$ is
the \emph{student's} top-$K$ set, not the teacher's; the teacher is then
evaluated at exactly those indices under both views. The support is therefore
on-policy, which is what makes the reverse-direction bound of
Theorem 3 the relevant one. We write $\bar{p}^{+}$ for $p^{+}$
restricted to $\mathcal{S}_t$ and renormalized.

\paragraph{Gate and target.} With $\gamma\in(0,1]$ the plausibility gate is
\begin{equation}
\mathcal{H}_t=\Big\{w\in\mathcal{S}_t:\ p^{+}(w)\ \ge\ \gamma\max_{w'\in\mathcal{S}_t}p^{+}(w')\Big\},
\end{equation}
and the target actually constructed by the implementation is
\begin{equation}
\label{eq:app-target}
\tilde{q}_t(w)\ \propto\
\begin{cases}
p^{+}(w)^{\,1+\lambda}\,p^{-}(w)^{-\lambda}, & w\in\mathcal{H}_t,\\[3pt]
e^{-F}, & w\in\mathcal{S}_t\setminus\mathcal{H}_t,
\end{cases}
\end{equation}
renormalized over $\mathcal{S}_t$. Two aspects of \eqref{eq:app-target} are
stated explicitly here because they are used in the analysis that follows.
First, tokens outside the gate are suppressed rather than left untilted, so the
gate determines the set on which the target places mass and not only the set on
which the tilt is applied. Second, the suppression uses a finite floor $F$ (we
use $F=10^{4}$) rather than $-\infty$. This keeps $\tilde{q}_t$ absolutely
continuous with respect to $\bar{p}^{+}$; with $-\infty$ the mixture used by
the Jensen--Shannon objective contains $0\cdot(-\infty)$ terms and is
undefined.

\paragraph{The corrupted view.} We instantiate $v^{-}$ by the forward-diffusion
corruption $v^{-}=\sqrt{\bar{\alpha}}\,v+\sqrt{1-\bar{\alpha}}\,\varepsilon$
with $\varepsilon\sim\mathcal{N}(0,I)$ applied to the preprocessed pixel
tensor. All experiments reported in the paper use $\bar{\alpha}=0$, i.e.\ the
corrupted view is \emph{pure Gaussian noise} and retains no information about
the image whatsoever. This is the extreme point of the schedule and is the
setting in which $p^{-}$ most closely realizes the pure language prior
$P_{\mathrm{LM}}(w\mid q,y_{<t})$ that Equation~(6) of the main text appeals to.
Counterfactual supervision also motivates CF-VLM \citep{cfvlm2025}, which
uses targeted scene changes to train causal sensitivity. Our noise view
instead removes image information while keeping the teacher's token layout
fixed; it does not supply an edited scene or a counterfactual answer.

\section{Theoretical Analysis}
\label{app:theory}

\subsection{Tilting Logits and Tilting Log-Probabilities Coincide}

The main text introduces the visual advantage as a logit difference and notes
that it estimates a pointwise mutual information only if the logits approximate
unnormalized log-probabilities. That caveat can be removed.

\medskip
\noindent\textbf{Lemma 1 (Exactness of the PMI estimator).}
\textit{Define the logit-space advantage $a^{\ell}(w)=\ell(v^{+})(w)-\ell(v^{-})(w)$
and the log-probability advantage
$a(w)=\log p^{+}(w)-\log p^{-}(w)$. Then $a^{\ell}$ and $a$ differ by a
constant that does not depend on $w$, and consequently the tilted targets they
induce are identical:}
\begin{equation}
\frac{p^{+}(w)\,e^{\lambda a^{\ell}(w)}}{\sum_{w'}p^{+}(w')\,e^{\lambda a^{\ell}(w')}}
\;=\;
\frac{p^{+}(w)\,e^{\lambda a(w)}}{\sum_{w'}p^{+}(w')\,e^{\lambda a(w')}}\,.
\end{equation}
\textit{Moreover $a(w)$ is not merely an estimator of the conditional pointwise
mutual information: it is exactly}
\begin{equation}
a(w)=\log\frac{P(w\mid v^{+},q,y_{<t})}{P(w\mid v^{-},q,y_{<t})} .
\end{equation}

\textit{Proof.} Since $\ell(u)(w)=\log P_{\phi}(w\mid u,q,y_{<t})+\log Z_u$,
\begin{equation}
a^{\ell}(w)=\log \frac{p^{+}(w)}{p^{-}(w)}+\big(\log Z_{v^{+}}-\log Z_{v^{-}}\big)
= a(w)+c ,
\end{equation}
with $c$ independent of $w$. Substituting $a^{\ell}=a+c$ into the tilted target
multiplies numerator and denominator by the same factor $e^{\lambda c}$, which
cancels. The second claim is immediate from the definition of $a$. $\blacksquare$

\medskip
This is exactly what the implementation does: it forms the contrast on
renormalized top-$K$ log-probabilities rather than on raw logits. Lemma~1 shows
this is not an approximation of the logit form but an equivalent
reparameterization of it, and that under $\bar{\alpha}=0$ the quantity being
amplified is a genuine log-likelihood ratio between the image-conditioned and
the image-free predictive distributions.

\subsection{Tilting Monotonically Increases Visual Grounding}

Proposition 1 in the main text argues that the tilt discounts prior-supported
tokens by inspecting the sign of a coefficient. The following strengthens it to
a quantitative monotonicity statement, and identifies exactly when the tilt has
no effect.

\medskip
\noindent\textbf{Proposition 2 (Monotone visual grounding).}
\textit{Let $\tilde{q}_{\lambda}$ denote the tilted target
\eqref{eq:app-target} viewed as a function of $\lambda\ge0$ on the gate
$\mathcal{H}_t$, and let $A(\lambda)=\mathbb{E}_{w\sim\tilde{q}_{\lambda}}[a(w)]$
be the expected visual advantage of the target. Then}
\begin{equation}
\frac{dA}{d\lambda}=\operatorname{Var}_{w\sim\tilde{q}_{\lambda}}\!\big(a(w)\big)\ \ge\ 0 ,
\end{equation}
\textit{with equality if and only if $a$ is $\tilde{q}_{\lambda}$-almost surely
constant. Consequently $A$ is non-decreasing in $\lambda$, $A(0)$ is the
expected visual advantage of the untilted privileged target, and the tilt is
inert precisely on those steps where the image changes every candidate's
log-probability by the same amount.}

\textit{Proof.} On $\mathcal{H}_t$ the family
$\tilde{q}_{\lambda}(w)\propto\bar{p}^{+}(w)e^{\lambda a(w)}$ is a
one-dimensional exponential family with natural parameter $\lambda$, sufficient
statistic $a$, and base measure $\bar{p}^{+}$. Its log-partition function
$\psi(\lambda)=\log\sum_{w\in\mathcal{H}_t}\bar{p}^{+}(w)e^{\lambda a(w)}$
satisfies the standard cumulant identities
\begin{equation}
\psi'(\lambda)=\mathbb{E}_{\tilde{q}_{\lambda}}[a]=A(\lambda),\qquad
\psi''(\lambda)=\operatorname{Var}_{\tilde{q}_{\lambda}}(a),
\end{equation}
obtained by differentiating under the finite sum. Hence
$A'(\lambda)=\psi''(\lambda)=\operatorname{Var}_{\tilde{q}_{\lambda}}(a)\ge0$,
and a variance vanishes exactly when its argument is almost surely constant.
$\blacksquare$

\medskip
Proposition 2 characterizes the effect of $\lambda$ quantitatively: the
target's expected visual advantage is monotone in $\lambda$ with growth rate
equal to the variance of $a$ under the target. Steps at which $a$ varies
strongly across candidates are reshaped in proportion to that variance, and
steps at which $a$ is nearly constant are left nearly unchanged. The reshaping
is therefore selective without an explicit token classifier, and $\lambda=0$
recovers Vision-OPD.

\subsection{Bounded Divergence: Corrected Statement}

Theorem 1 of the main text asserts a bound on
$D_{\mathrm{KL}}(p^{+}\|\tilde{q})$ with a constant depending on $\gamma$ and
$\lambda$. We restate it in two respects. First, the direction is reversed.
Because the gate suppresses tokens of $\mathcal{S}_t\setminus\mathcal{H}_t$ to
the floor $e^{-F}$, the forward divergence
$D_{\mathrm{KL}}(\bar{p}^{+}\|\tilde{q})$ is finite only by virtue of the floor
and scales linearly with $F$, so it admits no $F$-independent bound. The
reverse divergence $D_{\mathrm{KL}}(\tilde{q}\|\bar{p}^{+})$ does, since
$\operatorname{supp}\tilde{q}\subseteq\operatorname{supp}\bar{p}^{+}$ up to the
floor. Second, finiteness on its own follows from the finite vocabulary and
bounded logits without reference to the gate: if $\|\ell\|_\infty\le B$ then
$|a(w)|\le 2B$ for every $w$, gated or not. The statement below therefore
retains the dependence on $\gamma$ explicitly.

\medskip
\noindent\textbf{Theorem 3 (Gate-controlled divergence).}
\textit{Let $\operatorname{osc}_{\mathcal{H}_t}(a)=\max_{w\in\mathcal{H}_t}a(w)-\min_{w\in\mathcal{H}_t}a(w)$
and let $P_{\mathcal{H}}=\bar{p}^{+}(\mathcal{H}_t)$ be the mass the informative
view assigns to the gate. Then, ignoring the $O(e^{-F})$ contribution of the
floor,}
\begin{equation}
\label{eq:bound1}
\begin{aligned}
D_{\mathrm{KL}}\!\left(\tilde{q}_t \,\|\, \bar{p}^{+}_t\right)
&\ \le\ \lambda\operatorname{osc}_{\mathcal{H}_t}(a)+\log\tfrac{1}{P_{\mathcal{H}}}\\[2pt]
&\ \le\ \lambda\operatorname{osc}_{\mathcal{H}_t}(a)+\log K .
\end{aligned}
\end{equation}
\textit{If in addition the corrupted-view distribution is bounded below on the
gate, $p^{-}(w)\ge\delta$ for all $w\in\mathcal{H}_t$, then}
\begin{equation}
\label{eq:bound2}
\begin{aligned}
D_{\mathrm{KL}}\!\left(\tilde{q}_t \,\|\, \bar{p}^{+}_t\right)
&\ \le\ \lambda\log\tfrac{1}{\gamma\delta}+\log\tfrac{1}{P_{\mathcal{H}}}\\[2pt]
&\ \le\ \lambda\log\tfrac{1}{\gamma\delta}+\log K .
\end{aligned}
\end{equation}

\textit{Proof.} Write $Z=\sum_{w\in\mathcal{H}_t}\bar{p}^{+}(w)e^{\lambda a(w)}$,
so that $P_{\mathcal{H}}=\sum_{w\in\mathcal{H}_t}\bar{p}^{+}(w)$ is the $\lambda=0$
case. For $w\in\mathcal{H}_t$ we have
$\log\big(\tilde{q}_t(w)/\bar{p}^{+}(w)\big)=\lambda a(w)-\log Z$, hence
\begin{equation}
D_{\mathrm{KL}}(\tilde{q}_t\|\bar{p}^{+})=\lambda\,\mathbb{E}_{\tilde{q}_t}[a]-\log Z .
\end{equation}
Bounding the two terms separately,
$\mathbb{E}_{\tilde{q}_t}[a]\le\max_{\mathcal{H}_t}a$ and
$Z\ge P_{\mathcal{H}}\,e^{\lambda\min_{\mathcal{H}_t}a}$, so
\begin{equation}
D_{\mathrm{KL}}(\tilde{q}_t\|\bar{p}^{+})\le
\lambda\big(\max_{\mathcal{H}_t}a-\min_{\mathcal{H}_t}a\big)+\log\frac{1}{P_{\mathcal{H}}} .
\end{equation}
This is the first inequality of \eqref{eq:bound1}. The maximizer of
$\bar{p}^{+}$ always satisfies the gate condition, so
$P_{\mathcal{H}}\ge\max_w \bar{p}^{+}(w)\ge 1/K$, which gives the second.
For \eqref{eq:bound2}, decompose $a=\log p^{+}-\log p^{-}$. On $\mathcal{H}_t$
the gate forces $\gamma\max_{w}p^{+}(w)\le p^{+}(w)\le\max_{w}p^{+}(w)$, so
$\log p^{+}$ has oscillation at most $\log(1/\gamma)$ on $\mathcal{H}_t$. Under
the assumption $p^{-}\ge\delta$ on $\mathcal{H}_t$ and since $p^{-}\le1$, the
term $-\log p^{-}$ takes values in $[0,\log(1/\delta)]$ there and so has
oscillation at most $\log(1/\delta)$. The oscillation of a sum is at most the
sum of oscillations, giving
$\operatorname{osc}_{\mathcal{H}_t}(a)\le\log(1/\gamma)+\log(1/\delta)$.
Both steps use only values of $a$ on $\mathcal{H}_t$, which is why the
hypothesis is imposed on the gate rather than on all of $\mathcal{S}_t$; a lower
bound over the full top-$K$ support would be controlled by tokens the gate has
already suppressed and would give a substantially weaker constant.
$\blacksquare$

\medskip
Equation~\eqref{eq:bound2} separates the contributions of the two parameters.
The gate parameter $\gamma$ bounds the spread contributed by the informative
view: as $\gamma\to1$ the set $\mathcal{H}_t$ contracts onto the arg-max, the
first term vanishes and the bound reduces to $\log(1/\max_w\bar{p}^{+}(w))$,
while as $\gamma\to0$ the first term diverges. The factor $\delta$ is a
property of the corrupted view and is not constrained by the gate. Since the
tilt diverges as $p^{-}\to0$, a gate defined on $p^{+}$ does not by itself
exclude this mode; in the implementation the finite floor $F$ bounds it. The
two forms of each bound differ in how the gate mass is treated: replacing
$\log(1/P_{\mathcal{H}})$ by $\log K$ is worst-case over all top-$K$
distributions, and is loose whenever the informative view concentrates. We
measure $P_{\mathcal{H}}$, $\delta$ and $\operatorname{osc}_{\mathcal{H}_t}(a)$
in Appendix~\ref{app:constants} to determine the value of both forms at the
operating point $\lambda=1,\gamma=0.1,K=100$.

\subsection{Boundedness of the Jensen--Shannon Objective and Its Gradient}

The main text states that the Jensen--Shannon objective yields a bounded
gradient update. The following makes this precise and relates the bound to the
gate.

\medskip
\noindent\textbf{Proposition 4 (Bounded objective and gradient).}
\textit{Let $M_t=\rho\,\pi_\theta+(1-\rho)\tilde{q}_t$ and
$\mathrm{JSD}_\rho(\pi_\theta\|\tilde{q}_t)=\rho D_{\mathrm{KL}}(\pi_\theta\|M_t)+(1-\rho)D_{\mathrm{KL}}(\tilde{q}_t\|M_t)$.
Then for every $\lambda,\gamma,K,F$,}
\begin{equation}
0\ \le\ \mathrm{JSD}_\rho(\pi_\theta\|\tilde{q}_t)\ \le\ H(\rho)\ \le\ \log 2 ,
\end{equation}
\textit{where $H(\rho)=\rho\log\frac1\rho+(1-\rho)\log\frac1{1-\rho}$.
Furthermore the gradient with respect to the student's logits $z_t$ is}
\begin{equation}
\label{eq:jsdgrad}
\frac{\partial\,\mathrm{JSD}_\rho}{\partial z_t(w)}
=\rho\,\pi_\theta(w)\left[\log\frac{\pi_\theta(w)}{M_t(w)}-D_{\mathrm{KL}}(\pi_\theta\|M_t)\right],
\end{equation}
\textit{which satisfies $\big|\partial\,\mathrm{JSD}_\rho/\partial z_t(w)\big|\le\log 2$ at $\rho=\tfrac12$.}

\textit{Proof.} Since $M_t\ge\rho\pi_\theta$ pointwise,
$\log(\pi_\theta/M_t)\le\log(1/\rho)$ and hence
$D_{\mathrm{KL}}(\pi_\theta\|M_t)\le\log(1/\rho)$; symmetrically
$D_{\mathrm{KL}}(\tilde{q}_t\|M_t)\le\log\frac{1}{1-\rho}$. Combining with the
weights gives the bound $H(\rho)$, maximized at $\rho=\frac12$.

For the gradient, differentiate
$\mathrm{JSD}_\rho=\rho\sum_w\pi\log\pi+(1-\rho)\sum_w\tilde{q}\log\tilde{q}-\sum_w M\log M$
with respect to $\theta$. The terms arising from the dependence of $M$ on
$\pi$ cancel:
\begin{align}
\nabla_\theta \mathrm{JSD}_\rho
&=\rho\sum_w \nabla_\theta\pi(\log\pi+1)-\sum_w \nabla_\theta M(\log M+1) \nonumber\\
&=\rho\sum_w \nabla_\theta\pi\,\log\pi-\rho\sum_w \nabla_\theta\pi\,\log M \nonumber\\
&=\rho\sum_w \nabla_\theta\pi(w)\,\log\frac{\pi(w)}{M(w)} ,
\end{align}
where we used $\nabla_\theta M=\rho\nabla_\theta\pi$ and
$\sum_w\nabla_\theta\pi(w)=0$. Substituting the softmax Jacobian
$\partial\pi(w')/\partial z(w)=\pi(w')(\delta_{ww'}-\pi(w))$ yields
\eqref{eq:jsdgrad}. Finally $\pi(w)\log(\pi(w)/M(w))\le\pi(w)\log(1/\rho)\le\log(1/\rho)$
and $\pi(w)\log(\pi(w)/M(w))\ge\pi(w)\log\pi(w)\ge-1/e$, while
$D_{\mathrm{KL}}(\pi\|M)\le\log(1/\rho)$; at $\rho=\frac12$ both terms are
bounded by $\log2>1/e$ and the prefactor is $\frac12$. $\blacksquare$

\medskip
The bound depends on the mixture. For the reverse divergence
$D_{\mathrm{KL}}(\pi_\theta\|\tilde{q}_t)$ the analogue of \eqref{eq:jsdgrad}
contains $\log(\pi_\theta(w)/\tilde{q}_t(w))$ in place of
$\log(\pi_\theta(w)/M_t(w))$. On a token suppressed by the gate,
$\tilde{q}_t(w)=O(e^{-F})$, so this factor is of order $F$ and the
corresponding gradient contribution grows linearly with the floor depth. The
bound in Proposition 4 is independent of $F$ because $M_t\ge\rho\pi_\theta$
holds regardless of the magnitude of $\tilde{q}_t$. The guarantee concerns the distributional objective, rather than the
stability of a changed network architecture. Rational ANOVA Networks
\citep{ran2026}, for example, impose a positive denominator on learnable
rational units; our argument assumes the existing student architecture and
bounds its logit-space distillation gradient instead.
The choice of divergence
and the choice of gate therefore interact through $F$: under the
Jensen--Shannon objective the suppressed tokens contribute at most $\log2$ per
token, whereas under $D_{\mathrm{KL}}(\pi_\theta\|\tilde{q}_t)$ their
contribution is unbounded in $F$.

\subsection{Relation to Contrastive Decoding}
\label{app:vcd}

The tilted logit of Equation~(7) in the main text can be rewritten as
\begin{equation}
\label{eq:cfg}
\tilde{\ell}_t=\ell_t(v^{+})+\lambda\,a_t=(1+\lambda)\,\ell_t(v^{+})-\lambda\,\ell_t(v^{-}),
\end{equation}
which is exactly the functional form used by visual contrastive decoding
\citep{leng2024vcd} and, with a null conditioning in place of $v^{-}$, by
classifier-free guidance. Our plausibility gate $\mathcal{H}_t$ is likewise the
adaptive plausibility constraint of \citet{leng2024vcd}. We record this
correspondence explicitly; the difference between the two methods lies in where
the transformation is applied rather than in its form.

Contrastive decoding is an \emph{inference-time} procedure applied to the
\emph{deployed} model: every generated token requires a second forward pass
over the corrupted view, so the method permanently doubles decoding cost and
the underlying weights are never improved. VA-OPD applies the identical
transformation at \emph{training} time to the \emph{EMA teacher}, and uses the
result only as a distillation target. The student learns to reproduce the
contrastively sharpened distribution in a single pass, so the second forward is
paid once per training step and never at deployment. The extra teacher forward
is confined to the update phase, which already runs a teacher pass, and
inference is bit-for-bit the standard autoregressive loop.

The two settings also differ in what is modified. Contrastive decoding
reweights the candidates of a frozen model at each decoding step and leaves its
parameters unchanged, whereas VA-OPD uses the contrast only to define a
distillation target and updates the student's parameters. VA-OPD can therefore
be described as a training-time amortization of visual contrastive decoding,
with Proposition 2 characterizing the strength of the target being amortized as
a function of $\lambda$.
Other correction mechanisms act directly during generation: LLM-CAS
\citep{llmcas2026} selects temporary neuron perturbations, while Reflective
Confidence \citep{reflectiveconfidence2026} uses low-confidence states to
trigger reflection. These interventions clarify the distinction between
correcting a deployed trajectory and learning a target during training.

\section{Empirical Validation of the Theoretical Constants}
\label{app:constants}

Theorem 3 bounds the reshaping induced by the tilt in terms of quantities that
are defined pointwise at each generation step: the gate occupancy
$|\mathcal{H}_t|$, its mass $P_{\mathcal{H}}$ under the informative view, the
oscillation $\operatorname{osc}_{\mathcal{H}_t}(a)$, and the corrupted-view
floor $\delta=\min_{w\in\mathcal{H}_t}p^{-}(w)$. None of them requires
training, so all can be measured on a fixed model and used to evaluate the
bounds at the operating point $\lambda=1$, $\gamma=0.1$, $K=100$.

\paragraph{Protocol.} We sample $200$ prompts from the training distribution.
For each prompt the model generates one response by ancestral sampling at
temperature $1$ with at most $128$ new tokens; the generated tokens define the
positions at which everything below is evaluated, so the measurement is
on-policy in the same sense as training. At each position the support
$\mathcal{S}_t$ is the student's top-$K$ set, and the teacher is scored at
exactly those indices under the privileged crop $v^{+}$ and under the corrupted
view $v^{-}$ with $\bar{\alpha}=0$; the target $\tilde{q}_t$ is then built by
the same routine the trainer calls. We report two models: the base
model, which is the state the EMA teacher occupies at initialization, and the
VA-OPD checkpoint at step $65$, for which the measurement is self-consistent in
that the same weights supply both roles. This yields $10{,}714$ and $8{,}979$
token positions respectively. Table~\ref{tab:constants} reports per-position
medians and $95$th percentiles.

\begin{table}[t]
\centering\small
\setlength{\tabcolsep}{4pt}
\begin{tabular}{lcccc}
\toprule
 & \multicolumn{2}{c}{Base (teacher at init)} & \multicolumn{2}{c}{VA-OPD (trained)} \\
\cmidrule(lr){2-3}\cmidrule(lr){4-5}
Quantity & med. & p95 & med. & p95 \\
\midrule
$|\mathcal{H}_t|$                                  & 1.0 & 5.0 & 1.0 & 4.0 \\
$P_{\mathcal{H}}$                                  & 0.982 & 1.000 & 0.997 & 1.000 \\
$\operatorname{osc}_{\mathcal{H}_t}(a_t)$          & 0.00 & 4.50 & 0.00 & 4.38 \\
$\delta=\min_{\mathcal{H}_t}p^{-}$                 & 0.776 & 1.000 & 0.972 & 1.000 \\
\midrule
$\mathbb{E}_{\tilde{q}_t}[a_t]$                    & 0.05 & 3.81 & 0.01 & 3.86 \\
$\operatorname{Var}_{\tilde{q}_t}(a_t)$            & 0.000 & 0.798 & 0.000 & 0.671 \\
\midrule
$D_{\mathrm{KL}}(\tilde{q}_t\|\bar{p}^{+}_t)$      & 0.041 & 0.829 & 0.009 & 0.798 \\
\eqref{eq:bound1}, $P_{\mathcal{H}}$ form          & 0.07 & 4.54 & 0.01 & 4.51 \\
\eqref{eq:bound1}, $\log K$ form                   & 4.61 & 9.11 & 4.61 & 8.99 \\
\eqref{eq:bound2}, $P_{\mathcal{H}}$ form          & 2.64 & 8.37 & 2.36 & 8.28 \\
\eqref{eq:bound2}, $\log K$ form                   & 7.16 & 12.91 & 6.94 & 12.84 \\
\midrule
$\mathrm{JSD}_{\rho}$                              & 0.016 & 0.514 & 0.003 & 0.386 \\
\bottomrule
\end{tabular}
\caption{Per-position statistics of the quantities entering Theorem 3, measured
without training at $\lambda=1$, $\gamma=0.1$, $K=100$ over $10{,}714$ (base)
and $8{,}979$ (VA-OPD) generated token positions from $200$ prompts. Divergences
and bounds are in nats. Neither bound is violated at any position; the
$P_{\mathcal{H}}$ form of \eqref{eq:bound1} holds with equality wherever the
gate is a singleton.}
\label{tab:constants}
\end{table}

\paragraph{The gate is usually a singleton.} At $\gamma=0.1$ the gate admits a
single candidate at $57.7\%$ of positions for the base model and $67.4\%$ for
the trained one, and $\operatorname{osc}_{\mathcal{H}_t}(a)=0$ at $58.0\%$ and
$67.6\%$. At those positions $\tilde{q}_t$ is a point mass and the tilt has no
effect, so the update coincides with Vision-OPD. The reshaping is thus confined
to the minority of steps at which several candidates are individually
plausible, without any explicit token classifier; this is the behavior
Proposition 2 describes, with $\operatorname{Var}_{\tilde{q}_t}(a)$ equal to
zero at the median and $0.80$ at the $95$th percentile.

\paragraph{The bounds.} Both inequalities hold at every measured position. In
the $\log(1/P_{\mathcal{H}})$ form, \eqref{eq:bound1} is attained with equality
wherever the gate is a singleton: there $\operatorname{osc}=0$ and
$D_{\mathrm{KL}}(\tilde{q}_t\|\bar{p}^{+}_t)=\log(1/P_{\mathcal{H}})$ exactly,
which is why the median ratio of divergence to bound is $1.000$ for both
models. Replacing $\log(1/P_{\mathcal{H}})$ by $\log K$ costs about $4.5$ nats,
since $P_{\mathcal{H}}$ has median $0.982$ and $0.997$: the $\log K$ form is
determined by the worst case $P_{\mathcal{H}}=1/K$, which no measured position
approaches (the minimum over all positions is $0.60$). The same distinction
governs \eqref{eq:bound2} through $\delta$. Restricted to the gate, $\delta$ is
of order one (median $0.78$ and $0.97$) and the bound evaluates to $2.64$ and
$2.36$ nats; the corresponding minimum over the full top-$K$ support is
$1.7\times10^{-8}$ and $6.5\times10^{-10}$, at which the same expression would
read $24.8$ and $28.1$ nats and carry no information. Finally,
$\mathrm{JSD}_{\rho}\le\log 2$ is never violated, with a maximum of $0.6931$
against $\log 2=0.6931$.

\begin{figure}[t]
\centering
\includegraphics[width=\columnwidth]{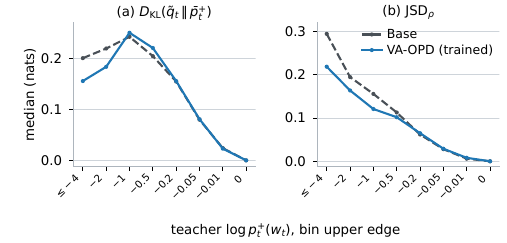}
\caption{Per-position medians of the reshaping term and the objective, with the
positions of Table~\ref{tab:constants} stratified by the teacher's
log-probability of the generated token under the informative view. Divergences
are in nats. Matching on this quantity removes the confidence shift between the
two models, leaving the reshaping term unchanged and the objective lower for the
trained model at uncertain positions. Bin populations range from $198$ to $4{,}376$ positions.}
\label{fig:strat}
\end{figure}

\paragraph{Confidence-matched comparison.} The trained model is uniformly more
confident than the base model: the teacher's median log-probability on the
generated token moves from $-0.091$ to $-0.013$ under $v^{+}$ and from $-0.145$
to $-0.024$ under $v^{-}$, and every marginal divergence in
Table~\ref{tab:constants} is compressed by that shift. Figure~\ref{fig:strat}
separates the shift from the quantities themselves by stratifying the same
positions on $\log p^{+}_t(w_t)$ and comparing the two models within matched
bins. This distinction is important when interpreting confidence as a
reliability signal. RACC \citep{racc2026} tracks confidence trajectories to
calibrate decisions in masked diffusion decoding; the present stratification
is a diagnostic of the autoregressive teacher and does not introduce such
a decoding policy.

The reshaping term $D_{\mathrm{KL}}(\tilde q_t\|\bar p^{+}_t)$, which is the
quantity Theorem 3 bounds, differs between the two models by at most $0.044$
nats in any bin and with no consistent sign across bins. At a given operating
confidence the tilt therefore reshapes the target by the same amount before and
after training, and the bounds describe both models in the same regime. The
objective $\mathrm{JSD}_{\rho}$ behaves differently: it is lower for the trained
model in every bin below $-0.5$ nats, by $0.011$ to $0.077$ nats, and the two
models agree to within $0.003$ nats above it. Since the student is scored on the
full image while the target is built from the privileged crop, this divergence
is what training reduces, and it is reduced where the model is uncertain and the
amplification has room to act, not where the prediction is already saturated.

\section{Implementation and Reproducibility Details}
\label{app:impl}

We record the exact configuration used for the reported runs. Training uses the
verl framework \citep{sheng2025hybridflow} with FSDP sharding and a vLLM
rollout engine on six NVIDIA A100 80\,GB GPUs. The optimizer is AdamW at a
constant learning
rate of $2\times10^{-6}$ after $10$ warm-up steps, with a train batch of $96$
prompts, $n{=}8$ rollouts per prompt, a maximum prompt length of $8192$ and a
maximum response length of $1024$ tokens, for one epoch. Gradient checkpointing
and optimizer offload are enabled, with a per-device token budget of $9216$.
Advantages use the GRPO estimator without standard-deviation normalization, and
no auxiliary KL-to-reference penalty is applied, so the only distributional
regularizer is the distillation term itself. Process-level self-rewards offer
another route to multimodal alignment, as in SR-MCR \citep{srmcr2026}; here
the supervisory distribution comes from paired teacher views rather than a
separate combination of coherence and grounding reward cues. Token-level importance-sampling
correction for the rollout--update mismatch is applied with a clip threshold of
$2.0$, and the PPO clipping range is asymmetric at $[0.2,0.3]$.

The distillation branch uses a top-$K$ of $K{=}100$ taken from the student,
an EMA teacher rate of $\tau{=}0.05$, and the generalized Jensen--Shannon
objective at $\rho{=}0.5$. The top-$K$ target is renormalized over the retained
candidates rather than augmented with an explicit tail bucket. The informative
view $v^{+}$ is the privileged bounding-box crop supplied by Vision-OPD
\citep{visionopd}; the corrupted view $v^{-}$ is generated by the forward-diffusion
corruption of Appendix~\ref{app:exact} with $\bar{\alpha}=0$, applied to the
already preprocessed pixel tensor so that the two views share an identical
token layout and the top-$K$ indices remain comparable. The contrast strength
is $\lambda=1$ and the gate threshold is $\gamma=0.1$, with a suppression floor
of $F=10^{4}$.

The unchanged visual-token interface also separates this configuration from
representation-level efficiency methods. Hybrid Token Compression
\citep{hybridtoken2026} compresses visual representations, and image-first
video encoding \citep{videoencoders2026} selects source tokens under a budget.
DrDiff \citep{drdiff2025} instead changes routing, attention, and diffusion
steps for long-text generation. Such mechanisms change the computation
being scheduled; VA-OPD retains the backbone and pays for its extra view
only in teacher updates.

Training-time teacher cost should also be distinguished from allocating
limited expert assistance across agents, as studied in Markets of Minds
\citep{marketsofminds2026}. Our fixed teacher configuration does not optimize
that allocation problem, so unchanged student inference alone is not a claim
about system-level resource optimality.

\section{Qualitative Case Studies}
\label{app:cases}

We compare the four 4B checkpoints in Table~\ref{tab:main}: the base model,
GRPO, Vision-OPD, and VA-OPD. All were re-evaluated in one pass with greedy
decoding, seed 42, and an identical serving stack on V\textsuperscript{*},
MMVP, HR-Bench 4K, and CV-Bench, using the judge of Section~\ref{sec:setup}.
Only VA-OPD answers Cases~\ref{tab:case1} and~\ref{tab:case2} correctly;
none answers Cases~\ref{tab:case3} and~\ref{tab:case4} correctly.
For V\textsuperscript{*}, MMVP, and HR-Bench 4K, the protocol appends
\emph{``Answer with the option's letter from the given choices directly''}.
The scored generations below are verbatim except for ellipsis-marked
truncation and Markdown emphasis rendered in bold; no answers were re-queried.
The left image is the model input; an additional image is a magnified crop
for the reader. Inspecting both repairs and persistent errors complements
aggregate accuracy: failure-driven workflow refinement \citep{failureworkflow2026}
likewise treats structured failure evidence as informative, although the
examples here do not edit workflows or serve as an optimization loop.

The confidently incorrect cases also warrant separating fluent domain-style
outputs from visual dependence. The Illusion of Expertise \citep{illusion2026}
studies persistent domain priors after narrow finetuning. Our selected cases
illustrate errors but do not establish that particular causal mechanism.
Nor do they establish broad domain scaling: Scaling Laws for Deepfake
Detection \citep{scaledf2025} studies data and domain diversity in a different
visual task, emphasizing a generalization axis absent from this case set.

\newcommand{\csfull}[2]{\includegraphics[width=\linewidth,height=#2cm,keepaspectratio]{case_imgs/#1}}

\begin{table*}[p]
\centering
\small
\renewcommand{\arraystretch}{1.15}
\setlength{\tabcolsep}{4pt}
\begin{tabular}{@{}p{2.2cm}|p{14.4cm}@{}}
\toprule
\multicolumn{2}{@{}c@{}}{\cellcolor{bg_prompt}\parbox{\dimexpr\linewidth-8pt}{\small\raggedright
\textbf{Q:} What color is the backpack carried by the man wearing a yellow shirt?
\par\vspace{3pt}{\centering\csfull{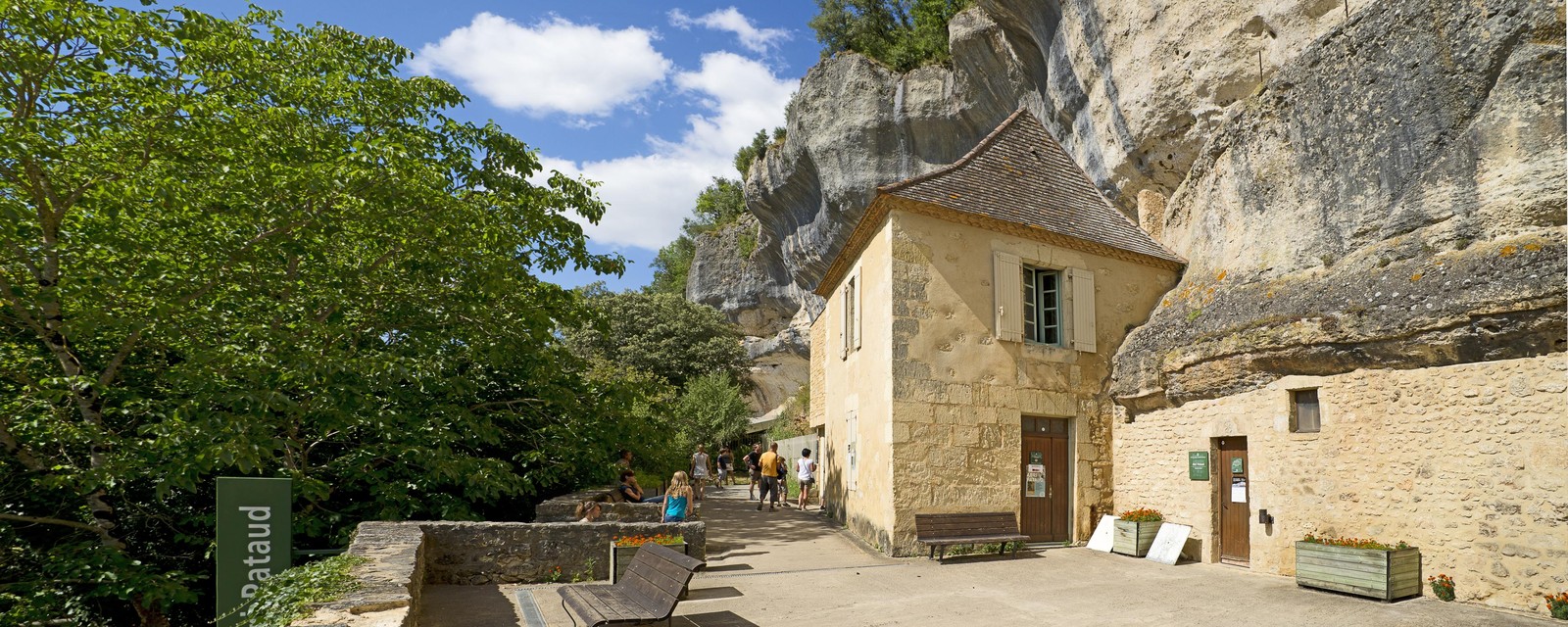}{3.2}\hspace{6pt}\csfull{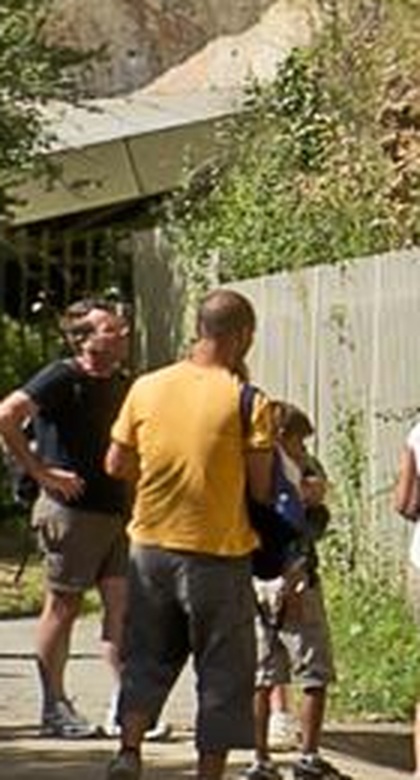}{3.2}\par}\vspace{3pt}
\textbf{Options:} (A) Black \quad (B) Red \quad (C) Green \quad (D) Blue \qquad
\textbf{Ground truth:} (D) Blue}}\\
\midrule
Qwen3.5-4B & Looking at the image, we can identify a man wearing a \textbf{yellow shirt} walking on the paved path near the stone building. \ldots{} he is carrying a \textbf{black backpack} --- it's visible on his back and contrasts with his yellow shirt. \newline \xmark\ \textbf{Answer:} \wrong{(A) Black} \\
\hline
GRPO & \ldots{} He is carrying a backpack on his back. The backpack appears to be red or reddish-orange in color, contrasting with his yellow shirt. This matches option (B) Red. \newline \xmark\ \textbf{Answer:} \wrong{(B) Red} \\
\hline
Vision-OPD & The man wearing a yellow shirt is carrying a backpack that appears to be \textbf{green}. Looking at the image, the backpack has a distinct green color, especially visible on the side and straps. \newline \xmark\ \textbf{Answer:} \wrong{(C) Green} \\
\hline
\rowcolor{bg_ours}
\textbf{VA-OPD (ours)} & The man wearing a yellow shirt is carrying a backpack that appears to be \textbf{blue}. \ldots{} The man in the yellow shirt is walking away from the camera. He has a backpack on his back. The backpack is clearly visible and is blue in color. \newline \cmark\ \textbf{Answer:} \correct{(D) Blue} \\
\bottomrule
\end{tabular}
\caption{HR-Bench 4K. The queried object occupies about $140\times260$
pixels of a $4032\times1612$ image, or $0.6\%$ of its area. The three baselines
each commit to a different color and each states that the color is plainly
visible; VA-OPD reports the annotated one.}
\label{tab:case1}

\vspace{8pt}

\begin{tabular}{@{}p{2.2cm}|p{14.4cm}@{}}
\toprule
\multicolumn{2}{@{}c@{}}{\cellcolor{bg_prompt}\parbox{\dimexpr\linewidth-8pt}{\small\raggedright
\textbf{Q:} How many surfboards are in the image?
\par\vspace{3pt}{\centering\csfull{}{3.2}\hspace{6pt}\csfull{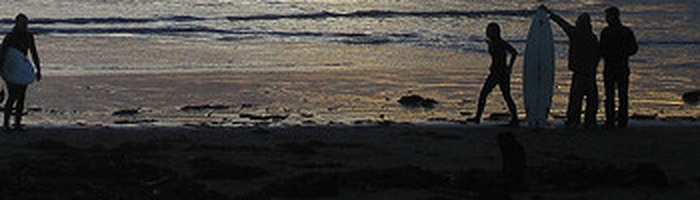}{1.5}\par}\vspace{3pt}
\textbf{Options:} (A) 4 \quad (B) 3 \quad (C) 2 \quad (D) 1 \quad (E) 0 \qquad
\textbf{Ground truth:} (C) 2}}\\
\midrule
Qwen3.5-4B & One person on the left is carrying a white surfboard under their arm. Two people on the right are standing near a white surfboard --- one appears to be holding it upright, and another may be assisting or standing beside it. That makes \textbf{3 surfboards} visible in total. \newline \xmark\ \textbf{Answer:} \wrong{(B) 3} \\
\hline
GRPO & \ldots{} there are three individuals holding surfboards: One person on the left is carrying a white surfboard under their arm. Two people on the right are standing together, each holding a surfboard upright. That's clearly \textbf{3 surfboards} visible in the foreground. \newline \xmark\ \textbf{Answer:} \wrong{(B) 3} \\
\hline
Vision-OPD & In the foreground, on the left, a person is holding \textbf{one} surfboard. On the right, two people are standing near \textbf{two} surfboards (one is upright, one is being held or leaned). That makes a total of \textbf{3} surfboards clearly visible in the foreground. \newline \xmark\ \textbf{Answer:} \wrong{(B) 3} \\
\hline
\rowcolor{bg_ours}
\textbf{VA-OPD (ours)} & One person is carrying a surfboard under their arm (left side). Two people are standing together on the right, and one of them is holding a surfboard upright. That's \textbf{2 surfboards} clearly visible in the foreground. \ldots{} the other figures in the water don't show clear boards. \newline \cmark\ \textbf{Answer:} \correct{(C) 2} \\
\bottomrule
\end{tabular}
\caption{CV-Bench. The scene is backlit and the figures are
silhouettes. The three-person group on the right holds one upright board between
them; each baseline assigns a board to a second member of the group and arrives
at three. VA-OPD attributes the board to a single person.}
\label{tab:case2}
\end{table*}

\begin{table*}[p]
\centering
\small
\renewcommand{\arraystretch}{1.15}
\setlength{\tabcolsep}{4pt}
\begin{tabular}{@{}p{2.2cm}|p{14.4cm}@{}}
\toprule
\multicolumn{2}{@{}c@{}}{\cellcolor{bg_prompt}\parbox{\dimexpr\linewidth-8pt}{\small\raggedright
\textbf{Q:} Is the sports car in the picture facing left or right?
\par\vspace{3pt}{\centering\csfull{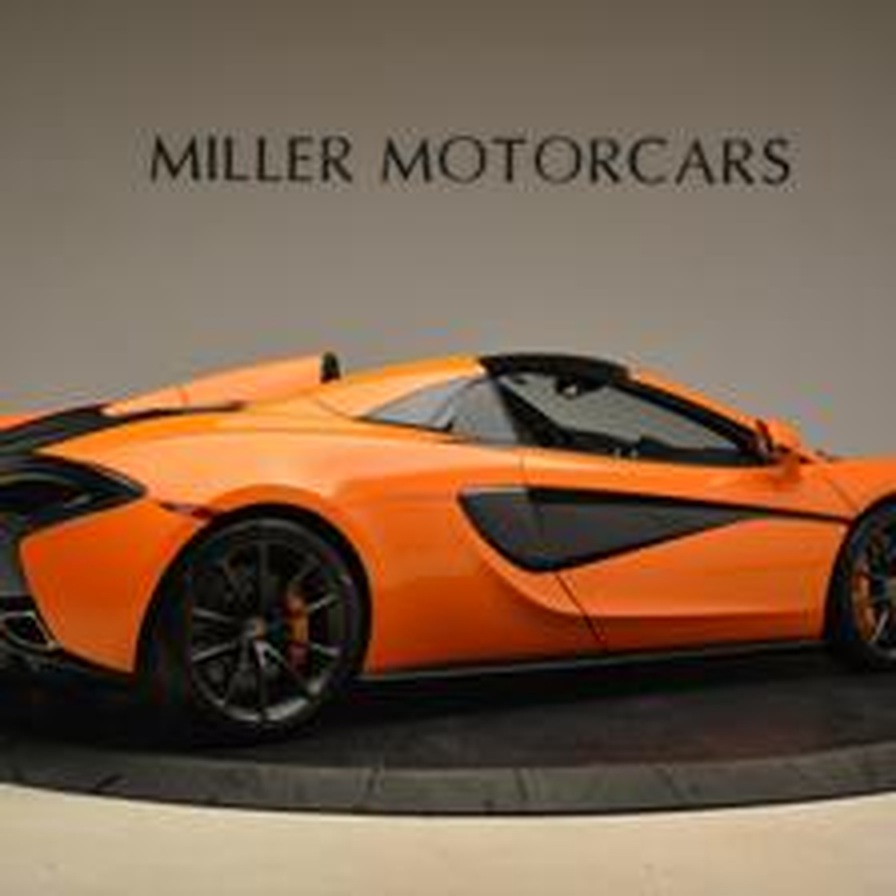}{3.3}\par}\vspace{3pt}
\textbf{Options:} (a) Left \quad (b) Right \qquad
\textbf{Ground truth:} (b) Right}}\\
\midrule
Qwen3.5-4B & The sports car in the picture is facing \textbf{left}. You can tell by the orientation of the front of the car --- the headlights, grille area, and front bumper are on the left side of the image, while the rear (with the taillights and exhaust) is on the right. \newline \xmark\ \textbf{Answer:} \wrong{(a) Left} \\
\hline
GRPO & The sports car in the image is oriented with its front pointing toward the left side of the frame. This can be determined by observing the shape of the front bumper, headlights, and overall aerodynamic design that tapers toward the left. \ldots{} \newline \xmark\ \textbf{Answer:} \wrong{(a) Left} \\
\hline
Vision-OPD & The sports car in the picture is facing \textbf{left}. You can tell by the orientation of the front of the car --- the headlights, grille, and front bumper are on the left side of the image, while the rear (with the taillights and exhaust) is on the right. \newline \xmark\ \textbf{Answer:} \wrong{(a) Left} \\
\hline
\rowcolor{bg_ours}
\textbf{VA-OPD (ours)} & The sports car in the picture is facing \textbf{left}. You can tell by the front of the car --- the headlights, grille area, and front bumper are on the left side of the image. The rear of the car (with the taillights and exhaust) is on the right. \newline \xmark\ \textbf{Answer:} \wrong{(a) Left} \\
\bottomrule
\end{tabular}
\caption{MMVP. The image is a $224\times224$ side profile in which
the headlights and taillights are not separately resolvable. All four models
nevertheless justify the orientation by citing headlights on the left and
taillights on the right, in nearly the same words, and all four select the same
option. The error is a property of the shared backbone: the privileged view
contains the same profile, so amplifying it against the corrupted view leaves
the reading unchanged.}
\label{tab:case3}

\vspace{8pt}

\begin{tabular}{@{}p{2.2cm}|p{14.4cm}@{}}
\toprule
\multicolumn{2}{@{}c@{}}{\cellcolor{bg_prompt}\parbox{\dimexpr\linewidth-8pt}{\small\raggedright
\textbf{Q:} What direction arrows are shown on the black sign?
\par\vspace{3pt}{\centering\csfull{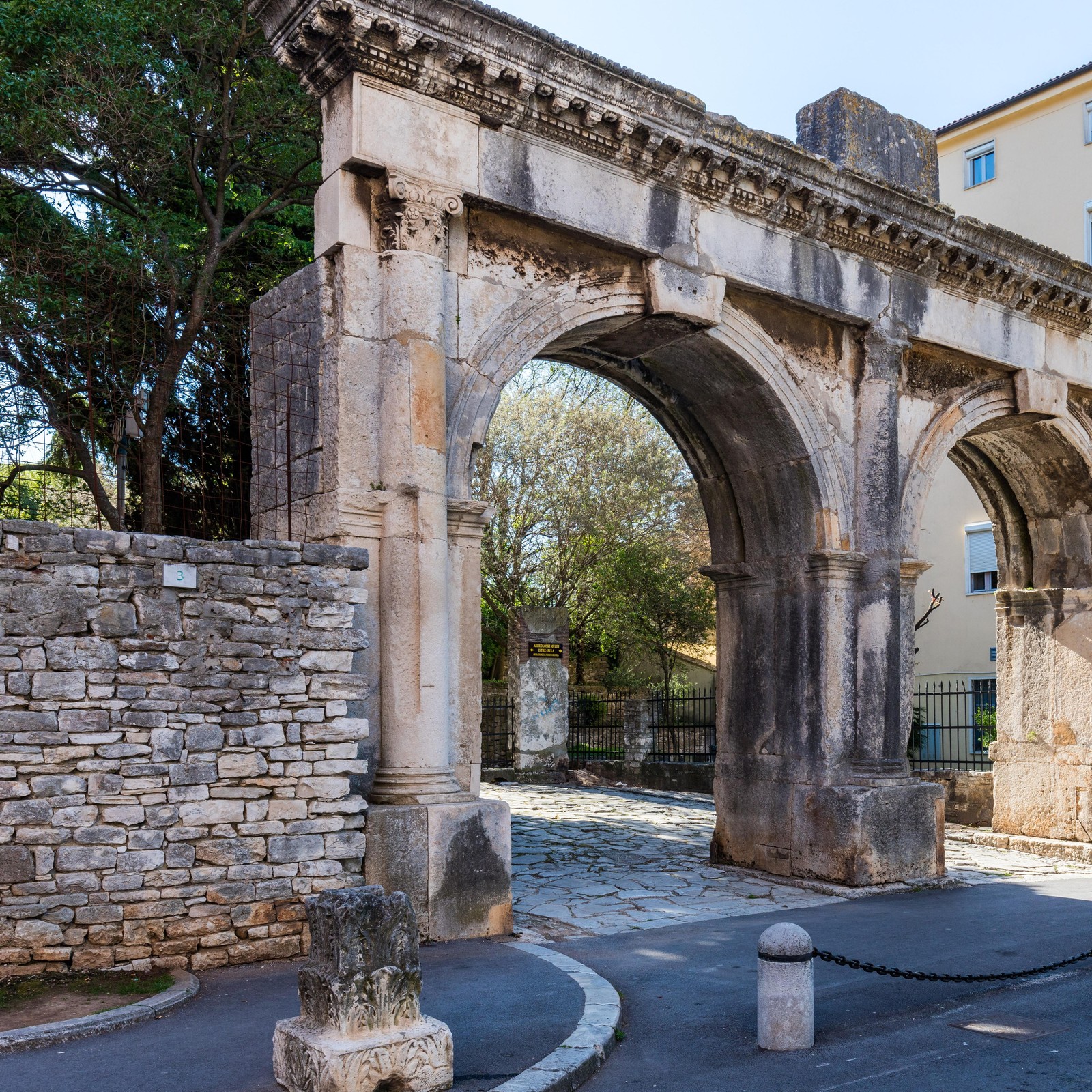}{3.1}\hspace{6pt}\csfull{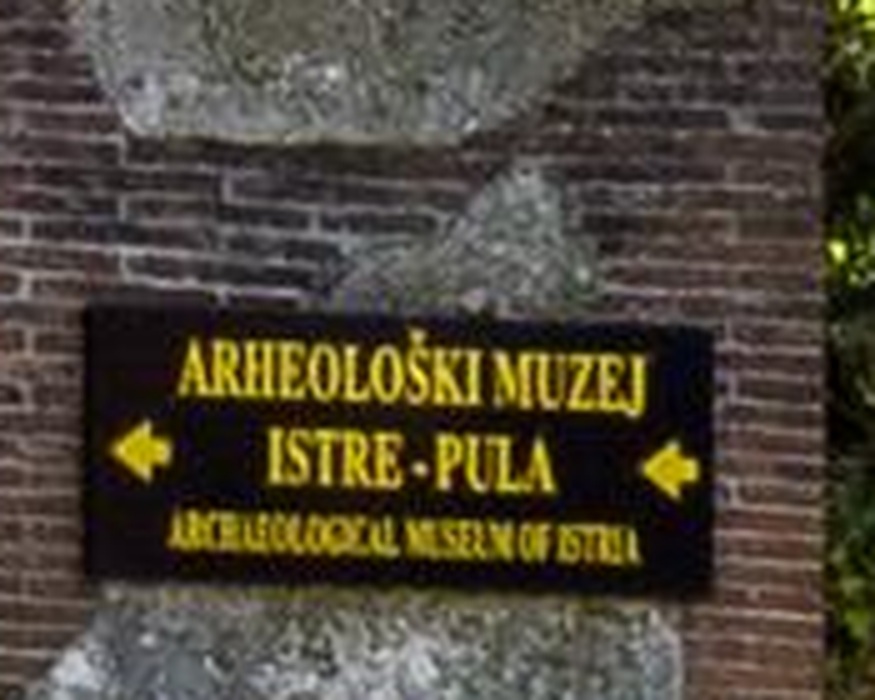}{2.7}\par}\vspace{3pt}
\textbf{Options:} (A) Both left and right arrows \quad (B) Two left arrows \quad (C) No arrows \quad (D) Two right arrows
\par\textbf{Ground truth:} (B) Two left arrows}}\\
\midrule
Qwen3.5-4B & \ldots{} there is a black sign mounted on a stone pillar in the background, visible through the archway. \ldots{} On either side of the text, there are \textbf{two yellow arrows pointing outward --- one to the left and one to the right}. \newline \xmark\ \textbf{Answer:} \wrong{(A) Both left and right arrows} \\
\hline
GRPO & The black sign \ldots{} reads ``ARHEOLO\v{S}KI MUZEJ ISTRE - PULA'' with arrows pointing in both directions --- one to the left and one to the right. \ldots{} you can see two yellow arrows: one pointing left and one pointing right. \newline \xmark\ \textbf{Answer:} \wrong{(A) Both left and right arrows} \\
\hline
Vision-OPD & The black sign in the image displays two yellow arrows: one pointing to the left and one pointing to the right. \newline \xmark\ \textbf{Answer:} \wrong{(A) Both left and right arrows} \\
\hline
\rowcolor{bg_ours}
\textbf{VA-OPD (ours)} & The black sign in the image reads: \textbf{ARHEOLO\v{S}KI MUZEJ ISTRE - PULA} and has \textbf{two yellow arrows}: one pointing \textbf{left} and one pointing \textbf{right}, flanking the text. \newline \xmark\ \textbf{Answer:} \wrong{(A) Both left and right arrows} \\
\bottomrule
\end{tabular}
\caption{HR-Bench 4K. The sign spans about $175\times140$ pixels of a
$4032\times4032$ image. All four models locate the sign and transcribe its text
correctly, and all four report one arrow in each direction; both arrows point
left. The failure is not in finding the evidence but in resolving the
orientation of a symbol a few pixels across.}
\label{tab:case4}
\end{table*}

The image-level cases delimit the scope of the evidence. Extending grounding
to coherent video generation would require temporal and entity-consistency
evaluation, as addressed by CoAgent \citep{coagent2025}. Robot-policy repair
through weight editing \citep{debugrobots2026} further distinguishes localized
instruction-grounding repairs from acquiring missing capabilities. The
present still-image comparisons do not evaluate either setting.

\FloatBarrier

\end{document}